%% file: main.tex
\documentclass[lettersize,journal]{IEEEtran}
\usepackage{csquotes}
\usepackage[table]{xcolor}
\usepackage{multirow}
\usepackage{booktabs}
\usepackage{caption}
\usepackage{placeins}

\usepackage{amsmath,amsfonts,amssymb}
\usepackage{amsthm}

\usepackage{array}
\usepackage{booktabs}
\usepackage{graphicx}
\usepackage[caption=false,font=normalsize,labelfont=sf,textfont=sf]{subfig}
\usepackage{stfloats}

\usepackage{algorithm}
\usepackage{algpseudocode}

\usepackage{textcomp}
\usepackage{url}
\usepackage{verbatim}
\usepackage{hyperref}
\usepackage{cite}
\usepackage{tikz}

\usepackage{xcolor}
\usepackage{tikz}
\usetikzlibrary{arrows.meta, positioning, calc, fit, backgrounds, decorations.pathreplacing}

\newtheorem{theorem}{Theorem}

\theoremstyle{definition}
\newtheorem{definition}{Definition}
\newtheorem{assumption}{Assumption}

\theoremstyle{remark}
\newtheorem{remark}{Remark}

\usepackage[normalem]{ulem}
\DeclareRobustCommand{\oldtxt}[1]{{\color{red}\sout{#1}}}

\newcommand{\oldeq}[1]{\begin{equation*}\color{red}#1\end{equation*}}
\definecolor{partA}{RGB}{0,140,60}

\DeclareRobustCommand{\cutA}[1]{{\color{partA}\sout{#1}}}
\definecolor{partB}{RGB}{214,90,0}

\DeclareRobustCommand{\cutB}[1]{{\color{partB}\sout{#1}}}
\definecolor{partC}{RGB}{110,40,190}

\DeclareRobustCommand{\cutC}[1]{{\color{partC}\sout{#1}}}
\newcommand{\figC}[1]{{\setlength{\fboxrule}{0.8pt}\setlength{\fboxsep}{-\fboxrule}\fcolorbox{partC}{white}{#1}}}
\definecolor{partD}{RGB}{0,130,150}

\DeclareRobustCommand{\cutD}[1]{{\color{partD}\sout{#1}}}

\definecolor{partE}{RGB}{200,0,120}

\DeclareRobustCommand{\cutE}[1]{{\color{partE}\sout{#1}}}

\definecolor{partFadd}{RGB}{0,128,0}

\definecolor{partG}{RGB}{230,110,0}

\newif\iffinalview \finalviewtrue
\iffinalview

\DeclareRobustCommand{\cutA}[1]{}
\DeclareRobustCommand{\cutB}[1]{}
\DeclareRobustCommand{\cutC}[1]{}
\DeclareRobustCommand{\cutD}[1]{}
\DeclareRobustCommand{\cutE}[1]{}
\DeclareRobustCommand{\oldtxt}[1]{}
\renewcommand{\oldeq}[1]{}
\renewcommand{\figC}[1]{#1}

\fi

\begin{document}

\input{manuscript/frontmatter/00_frontmatter}

\input{manuscript/sections/01_introduction}

\input{manuscript/sections/02_related_work}

\input{manuscript/sections/03_preliminaries}

\input{manuscript/sections/04_race_adaptive_intrinsic_estimator}
\input{manuscript/sections/06_integration_with_visual_slam}
\input{manuscript/sections/07_experiments}
\input{manuscript/sections/08_conclusion}
\input{manuscript/sections/09_acknowledgments_and_references}

\input{results/manuscript/vslam/supplement/tex/vslam_requested_tables}
\end{document}

%% file: manuscript/frontmatter/00_frontmatter.tex
\title{RACE: Real-Time Adaptive Camera Calibration via Control Theory }

\author{Hemant Kumar*, Kaustubh Joshi*, Nikhil Chopra
\thanks{* equal contribution\\
The authors are with Department of Mechanical Engineering, University of Maryland, College Park, MD, USA}

\thanks{This work was supported by DEVCOM Army Research Laboratory through agreement number W911NF-22-2-0040.}%
}



\maketitle

\begin{abstract}

Accurate camera intrinsics are fundamental to embodied perception systems, including autonomous robots, AR/VR platforms, localization, 3D reconstruction, visual odometry, and manipulation. However, most systems rely on static offline calibration that assumes fixed camera parameters. In practice, intrinsics can deviate due to thermal effects, mechanical disturbances, zoom or focus changes, or imperfect factory calibration, degrading perception performance over time. This paper presents RACE (Real-time Adaptive Camera Calibration), a framework for continuous online calibration of camera intrinsics from streaming visual observations. RACE updates intrinsic parameters through a Lyapunov-stable adaptive law that guarantees global exponential convergence and recovers the true parameters under known geometry, noise-free observations, and persistent excitation. Unlike conventional batch optimization based calibration, heuristic self-calibration, or learning-based approaches, RACE operates directly on streaming data without requiring training data, bundle adjustment, or finetuning. This work formulates online camera calibration as an adaptive estimation problem with rigorous stability and convergence guarantees. For practical real-world deployment, we integrate RACE with a Visual-SLAM (ORB-SLAM3), yielding a coupled system (RACE+VSLAM) whose stability is characterized through a small-gain input–output analysis. Extensive experiments in simulation and public benchmarks  including EuRoC, TUM RGB-D, and EuRoC-Raw, demonstrates rapid convergence, robustness to intrinsic drift, and continuous real-time calibration. {On EuRoC, coupled system reduces the median ATE by up to 23.58\% under initial perturbations and 47.18\% under mid-flight perturbations compared with the Baseline.} These results demonstrate the potential of RACE for long-term autonomous operation by enabling continuous intrinsic adaptation without explicit recalibration or manual intervention.


\end{abstract}


%% file: manuscript/sections/01_introduction.tex
\section{INTRODUCTION}
\label{sec:intro}

Camera intrinsic parameters (focal length, principal point, and distortion coefficients) define the projection from 3D world points to the 2D image plane and underpin a wide range of vision-based applications, including autonomous driving, robotics, 3D reconstruction, visual simultaneous localization and mapping (VSLAM), 3D algorithms, visual odometry, and augmented and virtual reality (AR/VR) \cite{kerbl20233d}, \cite{mur2017orb}, \cite{mildenhall2021nerf}, \cite{teed2021droid}, \cite{deng2025boost},\cite{hartley2003multiple}, \cite{teed2023deep}, \cite{cadena2017past}. In most practical systems, these parameters are estimated through an offline calibration procedure and subsequently assumed to remain constant. However, this assumption is often violated in real-world operation. In deployment, intrinsics parameters can deviate from their nominal values due to heating, zoom operations, vibrations, and shocks induce gradual or abrupt drift that invalidates the \enquote{fixed intrinsics} assumption of standard vision pipelines \cite{podbreznik2012assessing}, \cite{handel2007analyzing}.
Left uncorrected, such errors introduce geometric inconsistencies that propagate through downstream perception modules, leading to distorted depth estimates, warped maps, and degraded localization accuracy \cite{hagemann2023deep} \cite{nobre2017drift, cadena2017past}.
In safety-critical domains such as aerial robotics or autonomous driving, even minor errors can accumulate over time and cascade into catastrophic failures.
As robots increasingly operate for extended durations in dynamic, human-centric environments, maintaining accurate camera calibration throughout deployment has become a pressing challenge.
%

Existing calibration approaches provide only partial solutions to this problem. Target-based methods such as planar checkerboards calibration achieve high precision but require controlled environments, laborious multi-image collection, and interrupt normal operation\cite{zhang2000flexible}. Structure-from-motion and bundle adjustment techniques can refine intrinsics without dedicated targets, but typically operate offline and rely on large batch optimizations that are unsuitable for real-time deployment \cite{schonberger2016structure}. Learning-based approaches regress intrinsic parameters directly from images or integrate differentiable optimization into deep SLAM pipelines, improving automation but requiring extensive training data, substantial computational resources, and limited generalization across cameras and environments \cite{workman2015deepfocal}, \cite{bogdan2018deepcalib}, \cite{tang2018ba}, \cite{hagemann2023deep}, \cite{teed2021droid}. Several visual-inertial or SLAM-based estimators include intrinsics within the state vector, but these formulations face well-documented observability challenges and typically lack formal convergence guarantees for the intrinsic updates~\cite{nobre2017drift,yan2023joint}
%
Consequently, despite decades of research, a practical solution that is simultaneously online, training-free, computationally lightweight, theoretically grounded, and readily integrable with existing visual perception systems remains largely absent.

In this work we introduce \emph{RACE} ({Real-time Adaptive Camera Calibration}), a framework for continuous online calibration of camera intrinsics from streaming visual observations. RACE frames intrinsic \emph{calibration} as an \emph{adaptive control} problem. Treating intrinsics as dynamic states, RACE applies a lightweight Lyapunov-based update driven by reprojection errors. Under standard \emph{persistent excitation} (PE), i.e., sufficiently rich motion and scene variation, we establish global Lyapunov stability of the error dynamics, exponential convergence in the noise-free case, and global uniform ultimate boundedness (GUUB) under bounded measurement noise. The resulting update rule is computationally lightweight, training-free, and suitable for real-time operation on commodity CPUs. {We also consider radial distortion parameters~\cite{duane1971close}.} 

{We first formulate and evaluate RACE in a \emph{standalone} setting, where the geometric quantities required to construct the reprojection error, including 2D-3D correspondences and camera pose, are directly available. This isolates the intrinsic adaptation mechanism from errors introduced by a downstream state-estimation system and allows us to characterize its convergence, robustness to initialization error and measurement noise, and ability to track time-varying intrinsics. We refer to this configuration as \emph{standalone RACE}.} In fully autonomous operation no calibration target is present, and neither the camera pose nor explicit 2D–3D correspondences are available. We therefore integrate RACE with an existing Visual-SLAM (VSLAM) to obtain geometric constraints from estimated scene structure. This demonstrates that RACE can operate seamlessly with established VSLAM pipelines while continuously adapting intrinsic parameters during operation. The resulting coupled system (RACE+VSLAM)  forms a feedback interaction between calibration and state estimation. We analyze this interaction through an input–output \emph{(I/O)} stability framework and establish {a conditional local stability bound} for the combined system using a \emph{Small-Gain} argument. Extensive experiments on publicly available real- world datasets confirm that the approach operates reliably in practical robotic perception pipelines. Together, these capabilities enable adaptive intrinsic calibration across a spectrum of settings, ranging from controlled target-based calibration to fully autonomous robotic perception systems. Our contributions are three fold:

\begin{figure*}[t]
  \centering

  \figC{\includegraphics[trim = {0cm 4.8cm 0cm 3.1cm}, width=\linewidth]{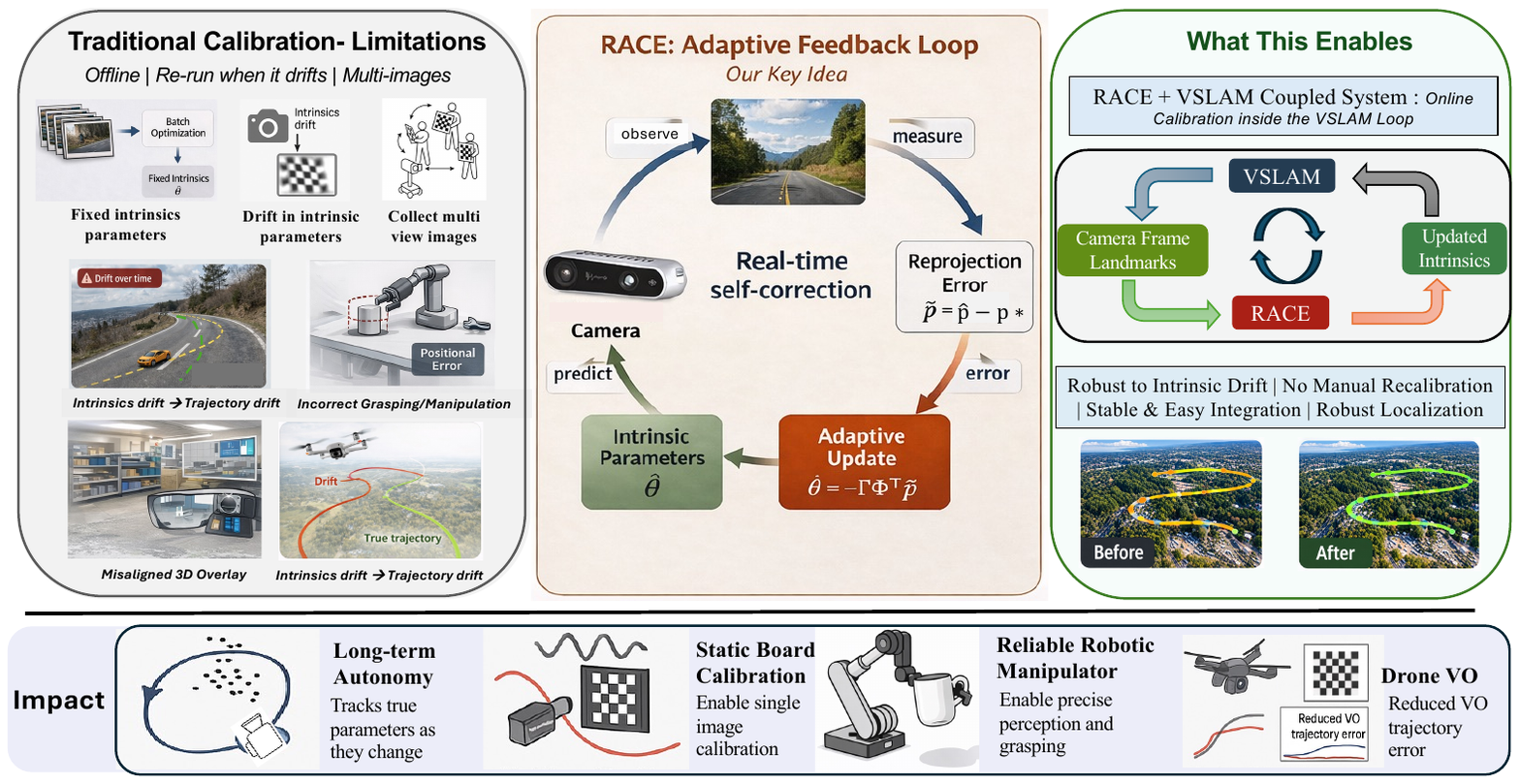}}
\caption{ \textbf{From static calibration to online adaptive calibration.} Conventional camera calibration is performed offline using multiple images and assumes fixed intrinsic parameters, making it sensitive to drift over long-duration operation and leading to degraded perception and trajectory estimation (left). In contrast, RACE formulates calibration as a real-time adaptive system (center), where reprojection error drives a continuous update of intrinsic parameters, enabling frame-by-frame self-correction without retraining or bundle adjustment. The same formulation is evaluated in the RACE+VSLAM loop (right), where trajectory accuracy depends on the sequence and perturbation. }
  \label{fig:Main Figure}
\end{figure*}

 \begin{itemize}
\item \textit{Provably Stable Adaptive Intrinsic Calibration:} We develop RACE, a Lyapunov-based adaptive estimator that treats camera intrinsics as dynamic states driven by reprojection error. We prove global stability of the estimation dynamics, exponential convergence to the true parameters under persistent excitation in the noise-free case Theorem \ref{thm:noisefree}, and ultimate bound on the parameter error under bounded measurement noise and intrinsic drift (Theorem~\ref{thm:noise}). The update law extends naturally to radial–tangential distortion parameters. By design, the update law runs on a single CPU core with only 8.53 ms of per-frame overhead, requiring neither offline bundle adjustment nor GPU acceleration. This work establishes a control-theoretic framework for online camera intrinsic estimation, with explicit stability and convergence guarantees.


\item \textit{Formal Stability Guarantee for the Calibration–VSLAM Feedback Loop:} We recast the coupled system (RACE+VSLAM) as a feedback interconnection of two input–output subsystems and derive a solver-agnostic sensitivity bound for the VSLAM back-end via the implicit function theorem applied to its optimality conditions. We prove that the closed-loop interconnection is input-to-output stable under an explicit small-gain condition (Theorem \ref{thm:coupled}), establishing a conditional
local stability and bounded-error guarantee for online intrinsic calibration operating within a visual SLAM pipeline.


\item \textit{Extensive Real-World Validation:} We extensively evaluate standalone RACE in simulation and on public benchmarks, including EuRoC MAV, TUM RGB-D, and EuRoC Raw. The experiments demonstrate rapid converge from substantially perturbed initial intrinsics and remains robust under sustained intrinsic drift. {On EuRoC and TUM RGB-D, standalone RACE reducing minimum error by up to 94\% relative to prior methods, with no failed sequence.} 
We further report the coupled system (RACE+VSLAM) results on EuRoC and TUM-VI under both initial and mid-flight intrinsic perturbations. On EuRoC, RACE+VSLAM reduces the dataset-level median ATE by up to 23.58\% under initial perturbations and 47.18\% under mid-flight perturbations.

\end{itemize}

RACE bridges the longstanding divide between laboratory calibration practices and the demands of lifelong autonomy by providing a provably stable, real-time, and training-free solution for online intrinsic calibration within perception systems.

%% file: manuscript/sections/02_related_work.tex
\section{Related Work}
We review four bodies of work most relevant to RACE: target-based calibration, target-free self-calibration, learning-based calibration and online calibration within SLAM/VIO pipelines.

\subsection{Target-Based Offline Calibration}

The dominant paradigm for estimating camera intrinsics uses images of a planar calibration target observed from multiple orientations, followed by nonlinear bundle adjustment to refine all parameters jointly \cite{791289}, \cite{5459336}, \cite{hartley2003multiple}. Zhang's flexible technique, which recovers intrinsics from a freely moved planar pattern, remains the de facto standard \cite{zhang2000flexible}, and practical toolboxes such as Kalibr extend this workflow to multi-camera and camera-IMU rigs \cite{furgale2013unified}. Modern implementations typically employ checkerboard, ArUco, or ChArUco fiducials for robust corner and marker-ID detection under moderate occlusion and perspective distortion~\cite{garrido2014automatic}, with efficient PnP solvers (e.g., EPnP) providing pose initialization~\cite{lepetit2009ep}. Subsequent work improves detection speed and robustness for squared markers~\cite{romero2018speeded}, while learning-based ChArUco detectors significantly increase recall under low-light and motion-blur conditions~\cite{berral2023deeparuco}. 
These methods achieve high accuracy in controlled settings but are inherently offline: calibration must be repeated whenever the optical system or operating environment changes, making them impractical for lifelong deployment.

\subsection{Target-Free Self-Calibration} 

Classical self-calibration eliminates the need for dedicated targets by exploiting multi-view geometric constraints such as the absolute conic or Kruppa equations, to recover intrinsics from unconstrained motion~\cite{faugeras1992camera}, \cite{maybank1992theory}, \cite{pollefeys1999self}. While theoretically elegant, these formulations accuracy are sensitive to noise, require sufficient camera-motion excitation, constrained by the number of features detected which are influenced by textures and light conditions.
Modern structure-from-motion pipelines such as \cite{schonberger2016structure}, \cite{hartley2003multiple} refine intrinsics as part of large-scale bundle adjustment and can produce accurate estimates given sufficiently many views. However, these systems operate in batch mode on pre-collected imagery and remain susceptible to degeneracies under restricted motions
making real-time deployment challenging in robotic systems.

\subsection{Learning-Based Calibration} 
Deep learning has been applied to automate calibration by regressing intrinsic parameters directly from images. Early work trained convolutional networks to predict focal length from unconstrained photographs~\cite{workman2015deepfocal}, subsequent methods extended this to wider camera models, including networks that regress both focal length and distortion for wide field-of-view cameras~\cite{bogdan2018deepcalib}. More recent diffusion-based approaches further expand the design space~\cite{he2025diffcalib}. 
While these supervised methods eliminate manual target placement, they require large annotated datasets, and accuracy degrades on cameras or conditions outside the training distribution
To reduce reliance on labeled data, self-supervised and hybrid strategies incorporate geometric consistency losses, minimizing reprojection errors or enforcing multi-view feature-track alignment to learn calibration from video without direct supervision~\cite{fang2022self}. A prominent example is BA-Net, which integrates differentiable bundle adjustment into a CNN~\cite{tang2018ba}. More recently, \cite{hagemann2023deep} embeds a differentiable intrinsic-optimization layer into DROID-SLAM~\cite{teed2021droid}, enabling the system to infer camera intrinsics from monocular video during inference. Despite these advances, learning-based calibrators involve large models, expensive offline training, and lack formal convergence guarantees, and their performance can degrade when camera motion or scene content falls outside the training distribution. These limitations hinder their adoption in safety-critical systems requiring lifelong reliability.

\subsection{Online Calibration in VO, VIO, and VSLAM} 
The need to maintain calibration during extended operation has motivated online approaches that update intrinsics concurrently with state estimation.  Filter and smoothing-based visual-inertial systems can augment the state vector with intrinsic parameters and estimate them alongside pose and structure~\cite{leutenegger2015keyframe}, \cite{qin2018vins}, \cite{nobre2017drift} \cite{ 9196524}, \cite{8423784}. An early and persistent difficulty is the limited observability of intrinsics under restricted motions, which can cause filter inconsistency and parameter drift.
Several SLAM systems also incorporate online intrinsic estimation within their optimization \cite{8793886}, \cite{heng2013camodocal, yan2023joint}, \cite{engel2017direct}, \cite{mur2017orb}. 
Recent targetless deep self-calibration methods, such as DroidCalib~\cite{hagemann2023deep}, optimize intrinsics from video by embedding a self-calibrating bundle-adjustment layer into a learned SLAM pipeline. While these efforts reflect a growing consensus that calibration should be a continuous process rather than a one-time initialization step, current online methods either depend on learning (with associated training overhead and domain limitations) or employ heuristic filtering without formal stability or convergence guarantees.

A complementary line of work in adaptive visual servoing estimates unknown camera parameters online using Lyapunov-based update laws~\cite{bishop1999adaptive}, \cite{chen2005adaptive}, \cite{hu2009adaptive}. These methods provide rigorous stability proofs under persistent excitation but are embedded within closed-loop servo tasks and have not been formulated as standalone intrinsic calibrators or analyzed in feedback with a SLAM.



\medskip \noindent\textbf{Summary}: RACE addresses the limitations identified above by formulating intrinsic calibration as an adaptive estimation problem with formal guarantees. Unlike target-based methods, it does not require repeated offline procedures, and the estimator converges from arbitrary initialization without the careful seeding required by optimization-based pipelines. Unlike learning-based approaches, it requires no training data and can be applied across cameras and environments by construction. Unlike existing online calibration modules within VO/VIO/VSLAM systems, RACE provides provable global stability and asymptotic convergence under persistent excitation, as well as bounded-error guarantees under noise. When coupled with a VSLAM, the resulting feedback interconnection is analyzed via a small-gain argument, yielding input-output stability guarantees that, to our knowledge, are absent from prior work. The update law adds only milliseconds of per-frame overhead on a single CPU core, making it suitable for real-time deployment on resource-constrained robotic platforms.

%% file: manuscript/sections/03_preliminaries.tex
\section{Preliminaries}
\label{sec:prelim}

This section establishes the camera projection model, extension to lens-distortion parameterization, and the stability tools from adaptive control and input-output theory that underpin the analysis in Sections~\ref{sec:race}-\ref{sec:slam}.

\subsection{Pinhole Camera Model}
\label{sec:prelim:pinhole}
We adopt the standard pinhole camera model\cite{hartley2003multiple}. Let the unknown ground-truth intrinsic parameters be $\theta^{\star} = [f_x^{\star},\, f_y^{\star},\, c_x^{\star},\, c_y^{\star}]^{\top}$, comprising the focal lengths $(f_x^{\star}, f_y^{\star})$ and the principal point $(c_x^{\star}, c_y^{\star})$, with zero skew assumed throughout. A 3D world point $X_w = [X_w,\, Y_w,\, Z_w]^{\top}$ is mapped to the camera frame by the rigid-body transformation
\begin{equation}
  X_c = R\, X_w + t, \qquad
  (R,\,t) \in \mathrm{SO}(3) \times \mathbb{R}^3,
  \label{eq:rigid}
\end{equation}
where $X_c = [X,\, Y,\, Z]^{\top}$ denotes the point in camera coordinates. The ideal (distortion-free) pixel projection is
\begin{equation}
  p^{\star} =
  \begin{bmatrix} u^{\star} \\ v^{\star} \end{bmatrix}
  =
  \begin{bmatrix}
    f_x^{\star}\, \tfrac{X}{Z} + c_x^{\star} \\[4pt]
    f_y^{\star}\, \tfrac{Y}{Z} + c_y^{\star}
  \end{bmatrix}.
  \label{eq:projection}
\end{equation}
A key observation for the adaptive formulation developed in Section~\ref{sec:race} is that~\eqref{eq:projection} is \emph{linear} in the intrinsic parameters. Specifically, stacking the pixel coordinates of a single correspondence yields
\begin{equation}
  p^{\star} = \Phi\, \theta^{\star},
  \qquad
  \Phi =
  \begin{bmatrix}
    X/Z & 0   & 1 & 0 \\
    0   & Y/Z & 0 & 1
  \end{bmatrix}
  \in \mathbb{R}^{2 \times 4},
  \label{eq:regressor}
\end{equation}
where the \emph{regressor} $\Phi$ encodes the geometric sensitivity of the pixel coordinates to each intrinsic parameter. When $N_t$ correspondences are observed at time~$t$, the per-point regressors are stacked to form $\Phi_t \in \mathbb{R}^{2N_t \times 4}$ and $p_t^{\star} \in \mathbb{R}^{2N_t}$, preserving the linear relation $p_t^{\star} = \Phi_t\, \theta^{\star}$. This structure is exploited directly by the RACE update law.

\subsection{Lens Distortion Model}
\label{sec:prelim:distortion}
Real lenses introduce nonlinear distortion that must be compensated for accurate calibration. We adopt the classical Brown-Conrady radial-tangential model \cite{duane1971close}. Let $x_n = X/Z$, $y_n = Y/Z$, $r^2 = x_n^2 + y_n^2$, and $d = [k_1,\, k_2,\, p_1,\, p_2]^{\top}$ collect the distortion coefficients. The distorted normalized coordinates are
\begin{align}
  x_d &= x_n(1 + k_1 r^2 + k_2 r^4)
         + 2p_1 x_n y_n + p_2(r^2 + 2x_n^2),
  \label{eq:distort_x} \\
  y_d &= y_n(1 + k_1 r^2 + k_2 r^4)
         + p_1(r^2 + 2y_n^2) + 2p_2 x_n y_n,
  \label{eq:distort_y}
\end{align}
and the distorted pixel projection is $u_d = f_x\, x_d + c_x$, $v_d = f_y\, y_d + c_y$. When distortion is included, the parameter vector is augmented to $\theta = [f_x,\, f_y,\, c_x,\, c_y,\, d^{\top}]^{\top}$ and the regressor $\Phi_t$ is adapted accordingly. The distortion-aware extension retains the original adaptive update structure through a first-order linearization, and its convergence performance is evaluated empirically in Section~\ref{sec:experiments}.


\subsection{Lyapunov Stability and Adaptive Estimation}
\label{sec:prelim:lyapunov}
We recall the key tools from adaptive control theory that underlie the RACE convergence analysis. Standard references include \cite{khalil2002nonlinear}, \cite{ slotine1991applied}, \cite{ioannou1996robust}.

\begin{definition}
    \label{def:lyapunov}
Consider the autonomous system $\dot{x} = f(x)$ with equilibrium $x = 0$. The equilibrium is \emph{stable in the sense of Lyapunov} if there exists a continuously differentiable function $V : \mathbb{R}^n \to \mathbb{R}_{\geq 0}$ satisfying $V(0) = 0$, $V(x) > 0$ for $x \neq 0$, and $\dot{V}(x) \leq 0$ along solutions. If, additionally, $\dot{V}(x) < 0$ for all $x \neq 0$, the equilibrium is \emph{asymptotically stable}. In adaptive estimation, the Lyapunov derivative is typically only negative semi-definite ($\dot{V} \leq 0$), which establishes stability and boundedness but not asymptotic convergence of all states. Convergence of the output error is recovered via the following classical result.
\end{definition}

\begin{definition}
    \label{lem:barbalat} 
If $f : [0,\infty) \to \mathbb{R}$ is uniformly continuous and $\lim_{t \to \infty} \int_0^t f(\tau)\, d\tau$ exists and is finite, then $f(t) \to 0$ as $t \to \infty$ \cite{slotine1991applied}. Convergence of the \emph{parameter} error (not merely the output error) requires that the regressor provides sufficient information over time. This is formalized by the persistent-excitation condition.
\end{definition}

\begin{definition}
    \label{def:PE} A bounded regressor $\Phi(t) \in \mathbb{R}^{m \times n}$ is \emph{persistently exciting} (PE) if there exist constants $\alpha > 0$ and $T > 0$ such that 
    
    \begin{equation}   \int_t^{t+T} \Phi^{\top}(\tau)\, \Phi(\tau)\, d\tau   \succeq \alpha\, I_n,   \qquad \forall\, t \geq 0.   \label{eq:PE} \end{equation}  
    
Under PE, the classical gradient adaptive law $\dot{\hat{\theta}} = -\Gamma\, \Phi^{\top} \Phi\, \tilde{\theta}$ with $\Gamma = \Gamma^{\top} \succ 0$ drives $\tilde{\theta} \to 0$ exponentially~\cite{ioannou1996robust}, \cite{narendra2012stable}, \cite{ sastry2011adaptive}. In the presence of bounded disturbances, exact convergence is replaced by ultimate boundedness.
\end{definition}

\begin{definition}
\label{def:GUUB} The solutions of $\dot{x} = f(t, x)$ are \emph{globally uniformly ultimately bounded} (GUUB) if there exists a compact set $\mathcal{B} \subset \mathbb{R}^n$ such that, for every initial condition $x(t_0)$, there exists a finite time $T(x(t_0)) \geq 0$ for which $x(t) \in \mathcal{B}$ for all $t \geq t_0 + T$. The set $\mathcal{B}$ is called the \emph{ultimate bound}.
    
\end{definition}

\subsection{Input-Output Stability and the Small-Gain Theorem}
\label{sec:prelim:smallgain}

{The stability analysis of coupled system (RACE+VSLAM) in Section~\ref{sec:slam} relies on the following input-output stability notions.} See \cite{khalil2002nonlinear, jiang1994small} for a comprehensive treatment.



Consider a system $\mathcal{S}$ mapping input $u \in \mathcal{L}_{\infty}^{m}$ to output $y \in \mathcal{L}_{\infty}^{p}$.

\begin{definition}[Finite-Gain $\mathcal{L}_{\infty}$ Stability]
\label{def:finitegain}
System $\mathcal{S}$ has \emph{finite $\mathcal{L}_{\infty}$ gain} $\gamma \geq 0$ if there exists $b \geq 0$ (depending on initial conditions) such that
\begin{equation}
  \|y\|_{\infty} \;\leq\; \gamma\,\|u\|_{\infty} + b.
  \label{eq:finitegain}
\end{equation}
\end{definition}

\noindent \textbf{Small-Gain Theorem} {\cite{jiang1994small, khalil2002nonlinear}}
\label{thm:smallgain}
Let $\mathcal{S}_1$ and $\mathcal{S}_2$ be connected in feedback (Fig.~\ref{fig:Small Gain network}), with finite $\mathcal{L}_{\infty}$ gains $\gamma_1$ and $\gamma_2$, respectively. If
\begin{equation}
  \gamma_1 \, \gamma_2 \;<\; 1,
  \label{eq:smallgain}
\end{equation}
then the closed-loop system is finite-gain $\mathcal{L}_{\infty}$ stable: all internal signals remain bounded.
In Section~\ref{sec:slam}, the VSLAM and the RACE estimator are identified as $\mathcal{S}_1$ and $\mathcal{S}_2$, their individual gains are bounded, and condition~\eqref{eq:smallgain} is verified.

%% file: manuscript/sections/04_race_adaptive_intrinsic_estimator.tex
\section{RACE: Adaptive Intrinsic Estimator}
\label{sec:race}

We now present the {RACE (Real-time Adaptive Camera Calibration)} framework. We formulate intrinsic calibration as an adaptive estimation problem (Section~\ref{sec:race:formulation}), derive the update law (Section~\ref{sec:race:law}), and establish its stability and convergence properties under both ideal (Section~\ref{sec:race:noisefree}) and noisy (Section~\ref{sec:race:noise}) conditions. Extensions to lens distortion parameterization model and persistent-excitation gating are discussed in Sections~\ref{sec:race:distortion} and~\ref{sec:race:gating}. {Section~\ref{sec:race:algorithm} gives the discrete-time implementation and the algorithm.}

\subsection{Problem Formulation}
\label{sec:race:formulation}

Our objective is to design an algorithm that continually adapts a camera's intrinsic parameters from a streaming monocular image sequence. The estimator must (i) drive the reprojection error to zero, (ii) provably converge to the true intrinsics, and (iii) remain robust to measurement noise and parameter drift. To isolate and rigorously analyze the convergence behavior of the intrinsic estimator, we begin under the following standard assumptions.

\begin{assumption}[Known Correspondences]
\label{as:corr}
At each time step~$t$, a set of $N_t \geq 1$ inlier 2D--3D correspondences $\{(p_{i,t}^{\star},\, X_{w,i})\}_{i=1}^{N_t}$ is available, where $p_{i,t}^{\star} \in \mathbb{R}^2$ is the observed pixel location and $X_{w,i} \in \mathbb{R}^3$ is the corresponding 3D point in world coordinates.
\end{assumption}

\begin{assumption}[Known Pose]
\label{as:pose}
The camera pose $(R_t,\, t_t) \in \mathrm{SO}(3) \times \mathbb{R}^3$ is known at each time step.
\end{assumption}

\noindent These assumptions are progressively relaxed as the paper develops, both Assumptions \ref{as:corr} and \ref{as:pose} are removed in Section \ref{sec:slam}, where correspondences and pose are instead obtained from a VSLAM, and stability of the resulting coupled system is established through a small-gain argument.

\medskip
\noindent\textbf{Error dynamics.} Let $\hat{\theta}_t$ denote the current intrinsic estimate and define the parameter error $\tilde{\theta}_t = \hat{\theta}_t - \theta^{\star}$. Projecting the 3D points with the estimated intrinsics and subtracting the observed pixels yields the stacked reprojection error
\begin{equation}
  \tilde{p}_t
  = \hat{p}_t - p_t^{\star}
  = \Phi_t\, \tilde{\theta}_t,
  \label{eq:error_dynamics}
\end{equation}
where $\Phi_t \in \mathbb{R}^{2N_t \times 4}$ stacks the per-point regressor from~\eqref{eq:regressor}. The linearity of~\eqref{eq:error_dynamics} in~$\tilde{\theta}_t$ is the structural property that enables the Lyapunov-based analysis below. Since the entries of $\Phi_t$ are the normalized coordinates $X/Z$ and $Y/Z$, the regressor is bounded whenever the observed points lie in front of the camera ($Z > Z_{\min} > 0$) a condition inherently satisfied for any point visible in the image. We denote this bound by $\|\Phi_t\| \leq \phi_{\max} < \infty$ and invoke it throughout the convergence analysis that follows.

\subsection{Adaptive Update Law}
\label{sec:race:law}

We propose the following continuous-time adaptive update for the intrinsic estimate:
\begin{equation}
  \dot{\hat{\theta}}_t
  = -\Gamma\, \Phi_t^{\top}\, \tilde{p}_t,
  \label{eq:update_law}
\end{equation}
where $\Gamma = \mathrm{diag}(\gamma_{f_x},\, \gamma_{f_y},\, \gamma_{c_x},\, \gamma_{c_y}) \succ 0$ is a constant diagonal adaptation gain matrix. Since the true intrinsics $\theta^{\star}$ are constant (or slowly varying), the parameter error evolves as $\dot{\tilde{\theta}}_t = \dot{\hat{\theta}}_t$. Substituting~\eqref{eq:error_dynamics} into~\eqref{eq:update_law} gives
\begin{equation}
  \dot{\tilde{\theta}}_t
  = -\Gamma\, \Phi_t^{\top}\, \Phi_t\, \tilde{\theta}_t,
  \label{eq:param_error_dynamics}
\end{equation}
which is the standard form of a gradient adaptive law driven by the instantaneous regressor \cite{ioannou1996robust, slotine1991applied}. The gain $\Gamma$ is tuned once and held fixed across all experiments. The complete procedure is summarized in Algorithm~\ref{alg:race}. {Section~\ref{sec:race:algorithm} gives its discrete-time implementation.}
\subsection{Noise-Free Stability and Convergence}
\label{sec:race:noisefree}

We first analyze the ideal setting in which the observed pixel coordinates $p_t^{\star}$ are noise-free, so that the error dynamics~\eqref{eq:error_dynamics} hold exactly. The following theorem establishes global stability and asymptotic convergence.

\begin{theorem}[Continuous-Time Stability and Convergence, Noise-Free Case]
\label{thm:noisefree}
Consider the adaptive intrinsic calibration system defined by~\eqref{eq:error_dynamics}-\eqref{eq:update_law} under Assumptions~\ref{as:corr} and \ref{as:pose}, with bounded
$\Phi(t)$ and {$\dot{\Phi}(t)$}. Then:
\begin{enumerate}
\item[(i)] All closed-loop signals are bounded: both $\tilde{\theta}_t$ and $\tilde{p}_t$ belong to $\mathcal{L}_{\infty}$.
\item[(ii)] The reprojection error converges asymptotically: $\tilde{p}(t) \to 0$ as $t \to \infty$.
\item[(iii)] If, additionally, the regressor $\Phi_t$ is persistently exciting (Definition~\ref{def:PE}), then the parameter error converges: $\tilde{\theta}(t) \to 0$ as $t \to \infty$.
\end{enumerate}
\end{theorem}

\begin{proof}
\textbf{Step~1 Lyapunov candidate and boundedness:} Define the positive-definite Lyapunov candidate
\begin{equation}
  V(t) = \tfrac{1}{2}\,
  \tilde{\theta}_t^{\top}\, \Gamma^{-1}\, \tilde{\theta}_t.
  \label{eq:lyapunov}
\end{equation}
Differentiating along the system trajectories and substituting the update law~\eqref{eq:update_law} yields
\begin{align}
  \dot{V}(t)
  &= \tilde{\theta}_t^{\top}\, \Gamma^{-1}\,
     \dot{\tilde{\theta}}_t
   = \tilde{\theta}_t^{\top}\, \Gamma^{-1}\,
     \bigl(-\Gamma\, \Phi_t^{\top}\, \tilde{p}_t\bigr)
     \notag \\
  &= -\tilde{\theta}_t^{\top}\, \Phi_t^{\top}\, \tilde{p}_t.
  \label{eq:vdot_step1}
\end{align}
Using $\tilde{p}_t = \Phi_t\, \tilde{\theta}_t$ from~\eqref{eq:error_dynamics}, we recognize that $\tilde{\theta}_t^{\top} \Phi_t^{\top} \tilde{p}_t = \tilde{p}_t^{\top} \tilde{p}_t$, so
\begin{equation}
  \dot{V}(t)
  = -\tilde{p}_t^{\top}\, \tilde{p}_t
  = -\|\tilde{p}_t\|^2
  \leq 0.
  \label{eq:vdot}
\end{equation}
Since $V(t) \geq 0$ and $\dot{V}(t) \leq 0$, the Lyapunov function is non-increasing, so $V(t) \leq V(0) < \infty$ for all $t \geq 0$, which implies $\tilde{\theta}_t \in \mathcal{L}_{\infty}$. Boundedness of $\tilde{p}_t$ follows from $\|\tilde{p}_t\| = \|\Phi_t\, \tilde{\theta}_t\| \leq \phi_{\max}\, \|\tilde{\theta}_t\| < \infty$. This establishes claim (i).

\medskip \textbf{Step~2 Reprojection error is $\mathcal{L}_2$ (square-integrable):} Integrating~\eqref{eq:vdot} from $0$ to $T$ and taking $T \to \infty$:
\begin{equation}
  \int_0^{\infty} \|\tilde{p}_t\|^2\, dt
  = V(0) - V(\infty)
  \leq V(0) < \infty,
  \label{eq:L2}
\end{equation}
so $\tilde{p}_t \in \mathcal{L}_2$.



\medskip
\textbf{Step~3 Uniform continuity:}
We establish uniform continuity of $\tilde{p}_t$ for the
continuous-time system. Differentiating
$\tilde{p}_t = \Phi_t\tilde{\theta}_t$ yields
\begin{equation}
    \dot{\tilde{p}}_t
    = \dot{\Phi}_t\tilde{\theta}_t
    + \Phi_t\dot{\tilde{\theta}}_t.
\end{equation}
Substituting the parameter error dynamics
$\dot{\tilde{\theta}}_t
= -\Gamma\Phi_t^\top\tilde{p}_t$ gives
\begin{equation}
    \dot{\tilde{p}}_t
    = \dot{\Phi}_t\tilde{\theta}_t
    - \Phi_t\Gamma\Phi_t^\top\tilde{p}_t.
    \label{eq:pdot}
\end{equation}
Since $\Phi_t$ and $\dot{\Phi}_t$ are bounded,
and $\tilde{\theta}_t$ and $\tilde{p}_t$
are bounded from Step~1, $\dot{\tilde{p}}_t$
is bounded. Consequently, $\tilde{p}_t$
is uniformly continuous.

\medskip \textbf{Step~4 Convergence of reprojection error:} From Steps 2 and 3, we have $\tilde{p}_t \in \mathcal{L}_2 \cap \mathcal{L}_{\infty}$ and $\tilde{p}_t$ is uniformly continuous. By Barbalat's Lemma (Lemma~\ref{lem:barbalat}),
\begin{equation}
  \tilde{p}(t) \to 0 \quad \text{as} \quad t \to \infty,
  \label{eq:p_converge}
\end{equation}
establishing claim (ii).


\medskip
\textbf{Step~5 Parameter convergence under PE:}
Suppose the PE condition~\eqref{eq:PE} holds.
The parameter error dynamics are given by
$\dot{\tilde{\theta}}_t =
-\Gamma\Phi_t^\top\Phi_t\tilde{\theta}_t$.
Under PE and boundedness of $\Phi_t$ and {$\dot{\Phi}_t$}, standard results
for adaptive systems~\cite{ioannou1996robust} establish global
uniform exponential stability of the parameter error
dynamics. Consequently, this yields,  $\tilde{\theta}(t)\to 0$ exponentially as
$t\to\infty$, establishing claim~(iii).
\end{proof}

\begin{remark}
\label{rem:global}
The convergence in Theorem~\ref{thm:noisefree} is \emph{global}: the Lyapunov function~\eqref{eq:lyapunov} is radially unbounded, so the result holds for any initial estimate $\hat{\theta}_0 \in \mathbb{R}^4$. This is a significant practical advantage over optimization-based calibration methods, which require a good initial guess to avoid local minima. In particular, RACE can calibrate a camera starting from an arbitrary initialization.
\end{remark}


\begin{remark}
\label{rem:monotone}
For a constant scalar adaptation gain $\Gamma=\gamma I$,
where $\gamma>0$, the non-increasing property
$\dot{V}\leq0$ implies
$\|\tilde{\theta}(t_b)\|\leq\|\tilde{\theta}(t_a)\|$
for all $t_b\geq t_a$, i.e., the estimate never moves
further from the truth. This monotonicity property is
standard in gradient adaptive laws~\cite{ioannou1996robust,
narendra2012stable}.
\end{remark}

\subsection{Robustness Under Bounded Measurement Noise {and Intrinsic Drift}}
\label{sec:race:noise}

In practice, pixel measurements are corrupted by sensor noise, quantization, motion blur, and correspondence errors. We model these effects as additive perturbations: $n_t \triangleq p_t^{\star}-p_t^{\text{obs}}$, where $n_t = [\eta_u,\, \eta_v]^{\top}$ satisfies $\|n_t\| \leq \eta_{\max}$ for some known bound $\eta_{\max} > 0$. {We additionally allow the true camera intrinsics $\theta_t^\star$ to vary over time with a bounded rate $\|\dot{\theta}_t^\star\|\leq M_d$.}
The perturbed error dynamics become
\begin{equation}
  \tilde{p}_t = \Phi_t\, \tilde{\theta}_t + n_t.
  \label{eq:noisy_error}
\end{equation}
The update law~\eqref{eq:update_law} is unchanged; the Lyapunov analysis acquires {additional disturbance terms due to measurement noise and intrinsic drift}.


\begin{theorem}[Robustness under Bounded Measurement Noise {and Intrinsic Drift}]
\label{thm:noise}
Consider the adaptive calibration system~\eqref{eq:noisy_error}-\eqref{eq:update_law} under Assumptions~\ref{as:corr}-\ref{as:pose}, with bounded measurement noise $\|n_t\| \leq \eta_{\max}$ {and bounded intrinsic drift $\|\dot{\theta}_t^\star\|\leq M_d$, where $\Gamma\succ0$ is constant}. Suppose the regressor $\Phi_t$ is persistently exciting and both $\Phi_t$ and $\dot{\Phi}_t$ are bounded. Then the parameter {tracking} error $\tilde{\theta}_t$ is globally uniformly ultimately bounded (GUUB)~\ref{def:GUUB}. As $\eta_{\max} \to 0$ {and $M_d\to0$,} the bound recovers the exponential convergence of Theorem~\ref{thm:noisefree}.
\end{theorem}


\begin{proof}
{For time-varying intrinsics, the parameter error satisfy:} ${
\dot{\tilde{\theta}}_t
= \dot{\hat{\theta}}_t-\dot{\theta}_t^\star
= -\Gamma\Phi_t^\top\Phi_t\tilde{\theta}_t
-\Gamma\Phi_t^\top n_t
-\dot{\theta}_t^\star
}$. Using the Lyapunov candidate~\eqref{eq:lyapunov} and substituting the perturbed error $\tilde{p}_t = \Phi_t\tilde{\theta}_t + n_t$:
\begin{equation}
  \dot{V}
  = -\|\Phi_t\tilde{\theta}_t\|^2
    - \tilde{\theta}_t^\top\Phi_t^\top n_t
    {
    - \tilde{\theta}_t^\top\Gamma^{-1}\dot{\theta}_t^\star}.
\end{equation}
Applying Young's inequality ($|a^\top b|\leq\tfrac{1}{2}\|a\|^2+\tfrac{1}{2}\|b\|^2$) to the noise cross-term {and Cauchy-Schwarz to the drift term} gives
\begin{equation}
  \dot{V}
  \leq -\tfrac{1}{2}\|\Phi_t\tilde{\theta}_t\|^2
       + \tfrac{1}{2}\eta_{\max}^2
       {
       + \frac{\sqrt{2}M_d}{\sqrt{\gamma_{\min}}}\sqrt{V}},
\end{equation}

%
where $\gamma_{\min}=\lambda_{\min}(\Gamma)>0$. {To establish the ultimate bound,
we express the parameter error dynamics as a
linear time-varying system} $\dot{\tilde{\theta}}_t
=A(t)\tilde{\theta}_t+\textbf{w}(t), $
{where} $ A(t)=-\Gamma\Phi_t^\top\Phi_t $ and $\textbf{w}(t)=-\Gamma\Phi_t^\top n_t
      -\dot{\theta}_t^\star$.  {Since $\|\Phi_t\|\leq\phi_{\max}$,
the combined disturbance satisfies}
\begin{equation}
{
\begin{aligned}
\|\textbf{w}(t)\|
&\leq \|\Gamma\|\|\Phi_t\|\|n_t\|
      +\|\dot{\theta}_t^\star\|\\
&\leq \|\Gamma\|\phi_{\max}\eta_{\max}+M_d
\triangleq\bar{w}.
\end{aligned}
}
\end{equation}
{Under persistent excitation,
the homogeneous system
$\dot{\tilde{\theta}}_t=A(t)\tilde{\theta}_t$
is globally uniformly exponentially stable
\cite{ioannou1996robust}.
Consequently, its state-transition matrix
$\Psi(t,\tau)$ satisfies} $\|\Psi(t,\tau)\|
\leq Ce^{-\lambda(t-\tau)}, t\geq\tau,$
{for some constants
$C\geq1$ and $\lambda>0$.
By the variation-of-constants formula,
the disturbed system satisfies}
\begin{equation}
{
\tilde{\theta}(t)
=
\Psi(t,t_0)\tilde{\theta}(t_0)
+\int_{t_0}^{t}\Psi(t,\tau)\textbf{w}(\tau)\,d\tau.
}
\end{equation}
{Taking norms and applying the
exponential stability and disturbance bounds yields}
\begin{equation}
{
\begin{aligned}
\|\tilde{\theta}(t)\|
&\leq Ce^{-\lambda(t-t_0)}
       \|\tilde{\theta}(t_0)\|  \quad+C\bar{w}\int_{t_0}^{t}
       e^{-\lambda(t-\tau)}\,d\tau\\
&=Ce^{-\lambda(t-t_0)}
       \|\tilde{\theta}(t_0)\| \quad+\frac{C\bar{w}}{\lambda}
       \left(1-e^{-\lambda(t-t_0)}\right).
\end{aligned}
}
\end{equation}
{As $t\to\infty$, the initial-error
contribution decays exponentially, giving} ${
\limsup_{t\to\infty}\|\tilde{\theta}(t)\|
\leq c\left(
\|\Gamma\|\phi_{\max}\eta_{\max}+M_d
\right),
}$ {where $c=C/\lambda>0$ depends on
$\Gamma$, the regressor bounds, and the PE
parameters $(\alpha,T)$. Thus, the tracking
error is globally uniformly ultimately bounded
\cite{khalil2002nonlinear}.
When $\eta_{\max}=M_d=0$, the disturbance vanishes
and the parameter error converges exponentially
to zero, recovering Theorem~\ref{thm:noisefree}.}
\end{proof}

\begin{remark}
\label{rem:noise_practical}
Theorem~\ref{thm:noise} guarantees that bounded measurement noise {and bounded intrinsic drift} do not destabilize the estimator: the intrinsic error remains confined to a neighborhood whose size is governed by {the measurement noise and intrinsic drift rate}. In practice, this means that under moderate degradation (e.g., low light, motion blur, or imperfect feature detection) {and gradual or periodic changes in camera intrinsics, RACE maintains bounded parameter tracking errors, supporting continuous online calibration as shown in Section \ref{sec:exp:ablation}.}
\end{remark}

\subsection{Extension to Lens Distortion}
\label{sec:race:distortion}

Real cameras rarely conform to the ideal pinhole model: radial and tangential distortion introduce nonlinear effects that must be compensated (Section~\ref{sec:prelim:distortion}). To handle this, the parameter vector is augmented to $\theta = [f_x,\, f_y,\, c_x,\, c_y,\, \mathbf{d}^{\top}]^{\top}$, where $\mathbf{d} = [k_1,\, k_2,\, p_1,\, p_2]^{\top}$ collects the distortion coefficients.
{Unlike the pinhole model, the distorted projection~\eqref{eq:distort_x}--\eqref{eq:distort_y} is nonlinear in the augmented parameter vector. We therefore employ a first-order approximation around the current estimate $\hat{\theta}_t$ to obtain a locally linear parameter-error model:}

\begin{equation}
  \tilde{p}_t
  \approx \Phi_t(\hat{\theta}_t)\, \tilde{\theta}_t,
  \label{eq:distort_linearized}
\end{equation}

where the regressor $\Phi_t(\hat{\theta}_t) \in \mathbb{R}^{2N_t \times \dim(\theta)}$ is the Jacobian of the distortion-aware projection with respect to $\theta$, evaluated at the current estimate. The update law~\eqref{eq:update_law} is then applied to the augmented parameter vector {using the linearized regressor:}
\begin{equation}
  \dot{\hat{\theta}}_t
  = -\Gamma\, \Phi_t(\hat{\theta}_t)^{\top}\, \tilde{p}_t.
  \label{eq:distort_update}
\end{equation}

\begin{remark}
\label{rem:distortion}
The regressor $\Phi_t$ is adapted to this distortion-aware model, and the same update law is applied to the augmented parameter vector $\theta = [f_x, f_y, c_x, c_y, \mathbf{d}]^\top$.  The extension employs a first-order
linearization of the nonlinear projection model,
and its convergence performance is validated
empirically Section~\ref{sec:experiments}.
\end{remark}

We validate the performance of the distortion-aware estimator in real-world datasets. {Including a single radial distortion coefficient does not increase the computational overhead and can be seamlessly integrated into the adaptive update law Section~\ref{sec:experiments} (see Table~\ref{tab:euroc_raw}). Although additional distortion parameters may affect the convergence rate, our experiments demonstrate effective convergence with distortion coefficients initialized to zero.}

\subsection{Persistent-Excitation Gating}
\label{sec:race:gating}

The convergence guarantees of Theorems~\ref{thm:noisefree} and~\ref{thm:noise} rely on the PE condition. In practice, the regressor $\Phi_t$ can become ill-conditioned during periods of low parallax, weak texture, or poor lighting, violating PE locally. To prevent degraded updates from corrupting the estimate, we gate the adaptation on an online PE monitor:
\begin{equation}
  \dot{\hat{\theta}}_t =
  \begin{cases}
    -\Gamma\, \Phi_t^{\top}\, \tilde{p}_t,
      & \text{if } \sigma_{\min}(\Phi_t^{\top} \Phi_t) \geq \delta, \\
    0,
      & \text{otherwise},
  \end{cases}
  \label{eq:gated_law}
\end{equation}
where $\delta > 0$ is a user-specified threshold on the smallest singular value of the information matrix. {When the gate is closed, $\hat{\theta}_t$ is frozen. For constant intrinsics, $\dot{V} = 0$ and $V$ does not increase. Under drift, $\dot{V} = -\tilde{\theta}_t^{\top}\Gamma^{-1}\dot{\theta}^{\star}_t$, so the error can grow by the drift accumulated while the gate is closed.} Once informative motion resumes and $\sigma_{\min}$ exceeds the threshold, updates resume automatically and convergence continues. We demonstrate the effectiveness of PE gating on challenging low-excitation sequences in Section~\ref{sec:experiments}.

\subsection{\texorpdfstring{{Discrete-Time Implementation} and Algorithm}{Discrete-Time Implementation and Algorithm}}
\label{sec:race:algorithm}

{The analysis in Sections~\ref{sec:race:noisefree} and~\ref{sec:race:noise} treats the update law~\eqref{eq:update_law} in continuous time. A camera delivers images at discrete times, so the implementation applies~\eqref{eq:update_law} once per frame as $\hat{\theta}_{t+1} = \hat{\theta}_t - \zeta\,\Gamma\,\Phi_t^{\top}\tilde{p}_t$, where the step size $\zeta > 0$ corresponds to the sampling interval. This is the update that Algorithm~\ref{alg:race} runs, and the coupled analysis in Section~\ref{sec:slam} starts from it. As with any gradient step, a step that is too large overshoots, and the error grows. Substituting the noise-free residual $\tilde{p}_t = \Phi_t\tilde{\theta}_t$ gives $\tilde{\theta}_{t+1} = (I - \zeta\,\Gamma\,\Phi_t^{\top}\Phi_t)\,\tilde{\theta}_t$, and the Lyapunov function $V$ in~\eqref{eq:lyapunov} does not increase from one frame to the next when}
\begin{equation}
  {\zeta\,\lambda_{\max}(\Gamma\,\Phi_t^{\top}\Phi_t) \leq 2.}
  \label{eq:step_condition}
\end{equation}
{Expanding $V$ in~\eqref{eq:lyapunov} along this recursion and using $\tilde{p}_t = \Phi_t\tilde{\theta}_t$ gives}
\begin{equation*}
  {\begin{aligned}
  V_{t+1} - V_t &= -\zeta\,\|\tilde{p}_t\|^2 + \tfrac{\zeta^2}{2}\,\tilde{p}_t^{\top}\Phi_t\,\Gamma\,\Phi_t^{\top}\tilde{p}_t\\
  &\leq -\zeta\left(1 - \tfrac{\zeta}{2}\,\lambda_{\max}(\Gamma\,\Phi_t^{\top}\Phi_t)\right)\|\tilde{p}_t\|^2 .
  \end{aligned}}
\end{equation*}
{The inequality holds since $\Phi_t\,\Gamma\,\Phi_t^{\top}$ and $\Gamma\,\Phi_t^{\top}\Phi_t$ have the same nonzero eigenvalues.} {Under~\eqref{eq:step_condition}, the boundedness in Theorem~\ref{thm:noisefree} also holds for the implemented update. Fig.~\ref{fig:gain_study} evaluates this condition on EuRoC.}

The standalone RACE algorithm is summarized in Algorithm~\ref{alg:race}. The update is fully defined by the adaptation gain $\Gamma$, the PE threshold $\delta$, and the step size $\zeta$. It requires no training data, no bundle adjustment, and no GPU acceleration: the per-frame computation consists of forming the regressor $\Phi_t$ and performing a single matrix-vector multiply, resulting in an average overhead of $8.53$\,ms on a single CPU core across all benchmarks evaluated in Section~\ref{sec:experiments}.

\begin{algorithm}[t]
\caption{RACE: Real-Time Adaptive Camera-Intrinsic Estimation}
\label{alg:race}
\begin{algorithmic}[1]
\Require Initial estimate
  $\hat{\theta}_0 = [f_x,\, f_y,\, c_x,\, c_y]^{\top}$;
  gain $\Gamma \succ 0$; PE threshold $\delta > 0$;
  step size $\zeta > 0$
\Ensure Estimated intrinsics {$\hat{\theta}_t \to \theta^{\star}$ under PE without noise}
\Statex \textit{(When distortion is enabled, $\hat{d}$ is augmented into $\hat{\theta}$.)}
\State \textbf{Assumptions:} Known 2D-3D correspondences;
  known pose $(R_t, t_t)$
\While{frames arrive}
  \State Detect 2D features
    $\{p_{i,t}^{\star}\}_{i=1}^{N_t}$;
    collect 3D points $\{X_{w,i}\}_{i=1}^{N_t}$
  \State Transform to camera frame:
    $X_{c,i} \leftarrow R_t\, X_{w,i} + t_t$
  \State Predict pixel locations:
    $\hat{p}_{i,t} \leftarrow
    \pi(X_{c,i};\, \hat{\theta}_t)$
  \State Compute reprojection error:
    $\tilde{p}_{i,t} \leftarrow
    \hat{p}_{i,t} - p_{i,t}^{\star}$
  \State Form regressor
    $\Phi_t \in \mathbb{R}^{2N_t \times \dim(\theta)}$
  \State Stack inlier set: $(\tilde{p}_t,\, \Phi_t)$
  \If{$\sigma_{\min}(\Phi_t^{\top} \Phi_t) \geq \delta$}
    \State $\dot{\hat{\theta}}_t \leftarrow
      -\Gamma\, \Phi_t^{\top}\, \tilde{p}_t$
    \State $\hat{\theta}_{t+1} \leftarrow
      \hat{\theta}_t + \zeta\, \dot{\hat{\theta}}_t$
  \Else
    \State $\hat{\theta}_{t+1} \leftarrow \hat{\theta}_t$
    \hfill $\triangleright$ \textit{Hold: insufficient PE}
  \EndIf
\EndWhile
\State \Return $\hat{\theta}$
\end{algorithmic}
\end{algorithm}

%% file: manuscript/sections/06_integration_with_visual_slam.tex
\section{Integration with Visual SLAM}
\label{sec:slam}

Section~\ref{sec:race} established the convergence of RACE under known 2D-3D correspondences and camera pose. In fully autonomous operation, however, no calibration target may be present, and both pose and scene structure must be estimated from the image stream itself. Moreover, as discussed in Section \ref{sec:intro}, intrinsic parameters may carry an initial offset from imperfect factory calibration or drift over time due to thermal effects, mechanical disturbances, or zoom and focus changes, precisely the conditions under which continuous online recalibration is most needed. This section addresses that setting by coupling RACE with a VSLAM system. The resulting system forms a feedback interconnection between calibration and state estimation, whose stability we analyze using a small-gain argument.

\subsection{System Architecture}
\label{sec:slam:architecture}

\begin{figure}
    \centering
    \figC{\includegraphics[width=0.75\columnwidth,trim={8cm 8cm 10cm 2.5cm},clip]{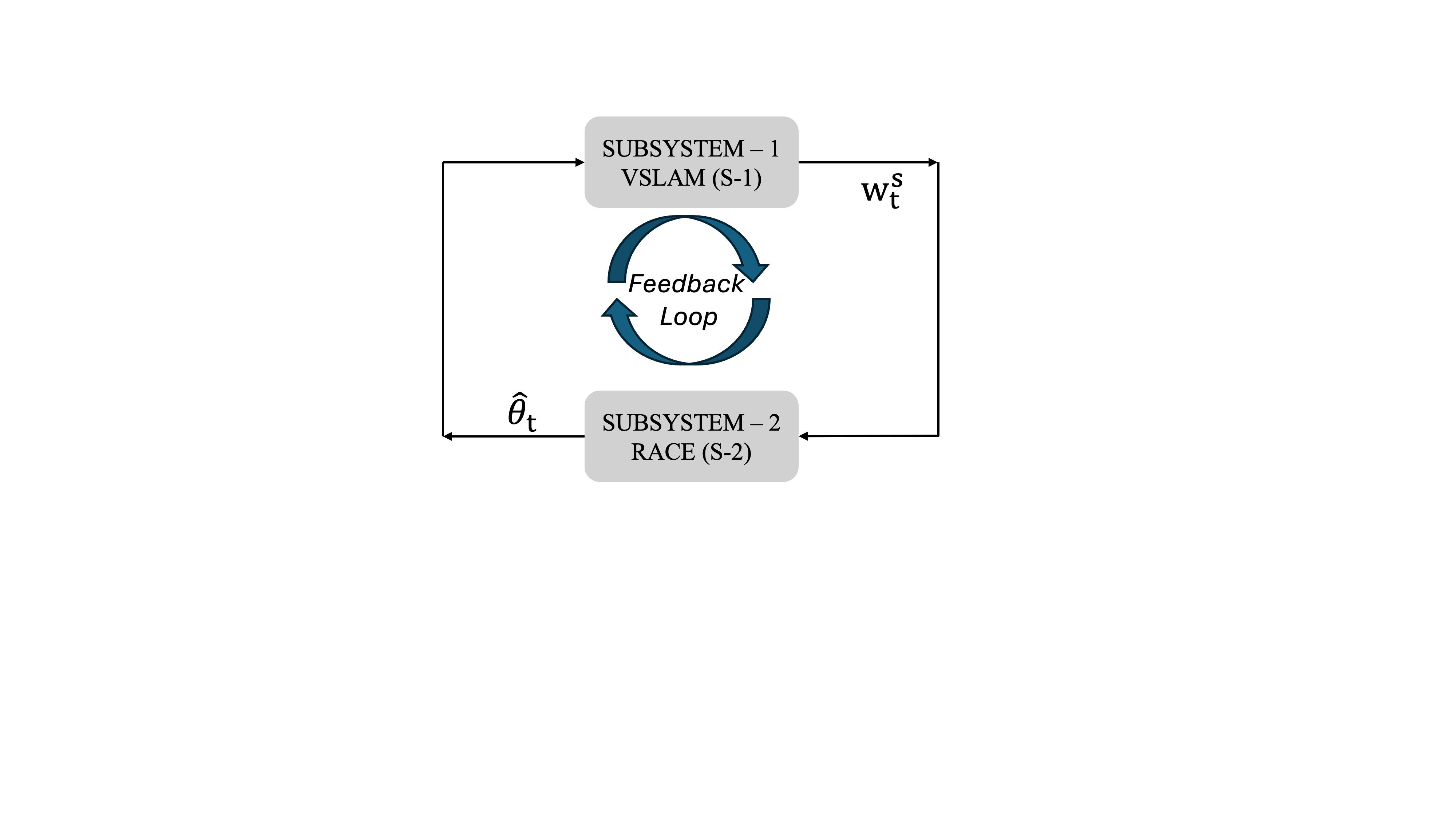}}
\caption{{Closed-loop interconnection of VSLAM and RACE under a small-gain framework.}}
    \label{fig:Small Gain network}
\end{figure}

The coupled system comprises two subsystems connected in feedback:

\begin{itemize}
\item \textbf{Subsystem~$\mathcal{S}_1$ (VSLAM):} Given a stream of images and intrinsic parameters $\hat{\theta}_t$, the VSLAM system estimates camera poses and 3D landmarks by minimizing a reprojection cost. Its output is the set of camera-frame landmark estimates $\hat{X}_{c,t}$, which serve as input to RACE.

\item \textbf{Subsystem~$\mathcal{S}_2$ (RACE):} Given the estimated camera-frame landmarks from $\mathcal{S}_1$, the RACE update law computes a refined intrinsic estimate $\hat{\theta}_{t+1}$, which is fed back to~$\mathcal{S}_1$.
\end{itemize}

\noindent Define the error signals:
\begin{align}
  \tilde{\theta}_t &= \hat{\theta}_t - \theta^{\star}
  &&\text{(intrinsic error)},
  \label{eq:theta_tilde_io} \\
  w_t^{s} &= \hat{X}_{c,t} - X_{c,t}^{\star}
  &&\text{(SLAM output error)}.
  \label{eq:ws_def}
\end{align}
%

The central question is whether the coupled system is stable: do $\tilde{\theta}_t$ and $w_t^{s}$ remain bounded, or can the feedback between imperfect calibration and imperfect state estimation cause divergence? We show that, under a small-gain condition, the coupled system maintains bounded calibration and state-estimation errors. In this analysis, we assume constant true camera intrinsics ($\dot{\theta}^{\star}=0$), without introducing intrinsic drift.

\subsection{RACE Residual Under VSLAM Uncertainty}
\label{sec:slam:residual}

When RACE operates within the coupled system, it receives estimated (rather than true) landmark positions from the VSLAM. We now characterize how the SLAM output error $w_t^{s}$ enters the RACE error dynamics.

The predicted pixel using the VSLAM landmark estimate is $\hat{p}_t = \Phi(\hat{X}_{c,t})\, \hat{\theta}_t$, where $\Phi(\cdot)$ denotes the regressor evaluated at the given camera-frame point. The measured pixel is $p_t^{\mathrm{meas}} = p_t^{\star} + \nu_t$, where $\nu_t$ is bounded measurement noise with $\|\nu_t\| \leq \bar{\nu}$.

Denoting $\Phi_t^{\star} = \Phi(X_{c,t}^{\star})$ and $\hat{\Phi}_t = \Phi(\hat{X}_{c,t})$, the reprojection residual is
\begin{equation}
  \tilde{p}_t
  = \hat{p}_t - p_t^{\mathrm{meas}}
  = \hat{\Phi}_t\, \hat{\theta}_t
    - \Phi_t^{\star}\, \theta^{\star} - \nu_t.
  \label{eq:residual_raw}
\end{equation}
Adding and subtracting $\hat{\Phi}_t\, \theta^{\star}$ on the right-hand side and rearranging:
\begin{align}
  \tilde{p}_t
  &= \hat{\Phi}_t (\hat{\theta}_t - \theta^{\star})
     + (\hat{\Phi}_t - \Phi_t^{\star})\, \theta^{\star}
     - \nu_t
  \notag \\
  &= \hat{\Phi}_t\, \tilde{\theta}_t + d_t,
  \label{eq:residual_decomposed}
\end{align}
where the aggregate disturbance is
\begin{equation}
  d_t
  = \tilde{\Phi}_t\, \theta^{\star} - \nu_t,
  \qquad
  \tilde{\Phi}_t
  \triangleq \hat{\Phi}_t - \Phi_t^{\star}.
  \label{eq:disturbance_def}
\end{equation}

Since the entries of $\Phi(\cdot)$ are ratios $X/Z$ and $Y/Z$, the regressor is Lipschitz in $X_c$ for $Z \geq Z_{\min} > 0$:
\begin{equation}
  \|\tilde{\Phi}_t\| \leq L_{\Phi}\, \|w_t^{s}\|,
  \label{eq:phi_lipschitz}
\end{equation}
where $L_{\Phi} > 0$ is the Lipschitz constant evaluated in a neighborhood of the true landmarks. The disturbance is therefore bounded by
\begin{equation}
  \|d_t\|
  \leq L_{\Phi}\, \|\theta^{\star}\|\, \|w_t^{s}\|
       + \|\nu_t\|
  \leq L_J\, \|w_t^{s}\| + \bar{\nu},
  \label{eq:disturbance_bound}
\end{equation}
where $L_J \triangleq L_{\Phi}\, \|\theta^{\star}\|$. Equation~\eqref{eq:residual_decomposed} has exactly the form of the perturbed error dynamics analyzed in Theorem~\ref{thm:noise}, with $d_t$ playing the role of the measurement noise.

\subsection{Input-Output Stability of the RACE Subsystem}
\label{sec:slam:gamma2}

The discrete-time RACE update using the SLAM-provided landmarks is
\begin{equation}
  \hat{\theta}_{t+1}
  = \hat{\theta}_t
    - \zeta\, \Gamma\, \hat{\Phi}_t^{\top}\, \tilde{p}_t.
  \label{eq:race_discrete_coupled}
\end{equation}
Substituting~\eqref{eq:residual_decomposed} and writing the
parameter error dynamics:
\begin{equation}
  \tilde{\theta}_{t+1}
  = (I - \zeta\, \Gamma\, H_t)\, \tilde{\theta}_t
    - \zeta\, \Gamma\, \hat{\Phi}_t^{\top}\, d_t,
  \label{eq:race_error_coupled}
\end{equation}
where $H_t = \hat{\Phi}_t^{\top}\hat{\Phi}_t$
is the instantaneous information matrix. {For the coupled setting, assume that
$\Gamma\succ0$ is constant, the information matrix
satisfies $H_t\succeq\underline{\lambda}I$ with
$\underline{\lambda}>0$ at each update, and the
regressor is bounded by
$\|\hat{\Phi}_t\|\leq\bar{\Phi}$.} {Since $\Gamma H_t$ is not necessarily
symmetric, we introduce the coordinate transformation
$\mathbf{z}_t=\Gamma^{-1/2}\tilde{\theta}_t$, yielding}
\begin{equation}
{
\mathbf{z}_{t+1}
=
(I-\zeta\Gamma^{1/2}H_t\Gamma^{1/2})\mathbf{z}_t
-\zeta\Gamma^{1/2}\hat{\Phi}_t^\top d_t.
}
\end{equation}
{The transformed system matrix is
symmetric. Let
$\gamma_{\min}=\lambda_{\min}(\Gamma)$ and
$\gamma_{\max}=\lambda_{\max}(\Gamma)$.
For a sufficiently small step size
$\zeta>0$,
the contraction bound satisfies}
$
{
\|I-\zeta\Gamma^{1/2}H_t\Gamma^{1/2}\|
\leq \rho_r<1.
}
$
Taking norms and using the disturbance
bound~\eqref{eq:disturbance_bound} gives
\begin{equation}
\begin{aligned}
{\|\mathbf{z}_{t+1}\|}
{\leq \rho_r\|\mathbf{z}_t\|} + \frac{\gamma_r}{\sqrt{\gamma_{\max}}}\|w_t^s\| + \frac{\beta_r}{\sqrt{\gamma_{\max}}}\|\nu_t\|, 
\end{aligned}
\label{eq:race_one_step}
\end{equation}
where
\begin{equation}
  \gamma_r \triangleq \zeta\, \|\Gamma\|\, \bar{\Phi}\, L_J,
  \qquad
  \beta_r \triangleq \zeta\, \|\Gamma\|\, \bar{\Phi}.
  \label{eq:race_gains}
\end{equation}
{Iterating this inequality, summing
the geometric series, and using
$\|\tilde{\theta}_t\|\leq
\sqrt{\gamma_{\max}}\|\mathbf{z}_t\|$ and
$\|\mathbf{z}_0\|\leq
\|\tilde{\theta}_0\|/\sqrt{\gamma_{\min}}$
establishes}
\begin{equation}
  \boxed{
  \|\tilde{\theta}\|_{\infty}
  \leq C_R
       + K_r\, \|w^{s}\|_{\infty}
       + K_{\nu}\, \|\nu\|_{\infty},
  }
  \label{eq:race_io}
\end{equation}
where
\begin{equation}
\begin{aligned}
C_R &=
\sqrt{\frac{\gamma_{\max}}{\gamma_{\min}}}
\|\tilde{\theta}_0\|,
K_r &= \frac{\gamma_r}{1-\rho_r},
K_{\nu} &= \frac{\beta_r}{1-\rho_r}.
\end{aligned}
\label{eq:race_io_constants}
\end{equation}

This establishes that the RACE subsystem is
input-output stable with finite $\ell_{\infty}$
gain $K_r$ from the SLAM disturbance $w^{s}$
to the intrinsic error $\tilde{\theta}$.

\subsection{Input-Output Stability of the VSLAM Subsystem}
\label{sec:slam:gamma1}

We now bound the sensitivity of the VSLAM output to perturbations in the intrinsic parameters. The VSLAM solves, at each time step~$t$, a local nonlinear least-squares problem
\begin{equation}
  \hat{z}_t
  = \arg\min_{z}\; F_t(z;\, \theta,\, y),
  \label{eq:slam_opt}
\end{equation}
where $z$ collects the optimization variables inducing camera poses and landmark positions, $\theta$ denotes the camera intrinsics, and $y$ denotes the measurement data. {We fix a reference camera pose and the map scale in both the nominal and the estimated solutions of~\eqref{eq:slam_opt}, which removes the global rotation, translation and scale ambiguity (gauge freedom) of monocular bundle adjustment.}

\begin{assumption}[VSLAM Regularity]
\label{as:slam_regularity}
The following conditions hold:
\begin{enumerate}
\item[(i)] The cost $F_t(z;\, \theta,\, y)$ is $C^2$ in a neighborhood of the nominal solution for every~$t$.
\item[(ii)] There exists a nominal configuration $(z_t^{\star},\, \theta^{\star},\, y_t^{\star})$ satisfying $\nabla_z F_t(z_t^{\star};\, \theta^{\star},\, y_t^{\star}) = 0$.
\item[(iii)] {In a neighborhood of the nominal solution, $\nabla_{zz}^2 F_t \succeq \mu\, I$ with $\mu > 0$, and $\|\nabla_{z\theta}^2 F_t\|$ and $\|\nabla_{zy}^2 F_t\|$ are bounded, uniformly in~$t$.}
\item[(iv)] The perturbations $\|\tilde{\theta}_t\|$ and $\|n_t\|$ remain within {the neighborhood of (iii),} where the implicit function theorem is valid.
\item[(v)] The output mapping $g$ that extracts the camera-frame landmark position $\hat{X}_{c,t} = g(\hat{z}_t)$ is Lipschitz with constant $L_g$ on the bounded operating set.
\end{enumerate}
\end{assumption}

\noindent Under Assumption~\ref{as:slam_regularity}, the stationarity condition $\nabla_z F_t = 0$ defines, via the implicit function theorem, a locally $C^1$ mapping $\hat{z}_t = \psi_t(\theta,\, y)$. Perturbing around the nominal solution, the SLAM state error satisfies,
\begin{equation}
  \|\hat{z}_t - z_t^{\star}\|
  \leq L_{\theta}\, \|\tilde{\theta}_t\|
       + L_y\, \|n_t\|,
  \label{eq:slam_sensitivity}
\end{equation}

where {$L_{\theta} = \mu^{-1}\sup\|\nabla_{z\theta}^2 F_t\|$ and $L_y = \mu^{-1}\sup\|\nabla_{zy}^2 F_t\|$ follow from implicit differentiation of $\nabla_z F_t = 0$}, and $n_t = y_t - y_t^{\star}$ represents the measurement noise entering the VSLAM.

The SLAM output used by RACE is the camera-frame landmark position $\hat{X}_{c,t} = g(\hat{z}_t)$, where $g$ is a smooth mapping.
By Assumption~\ref{as:slam_regularity}-(v), the SLAM output error satisfies
\begin{equation}
  \|w_t^{s}\|
  = \|g(\hat{z}_t) - g(z_t^{\star})\|
  \leq L_g\, \|\hat{z}_t - z_t^{\star}\|.
  \label{eq:ws_lipschitz}
\end{equation}
Substituting~\eqref{eq:slam_sensitivity} into~\eqref{eq:ws_lipschitz} yields the VSLAM input--output bound:
\begin{equation}
  \boxed{
  \|w_t^{s}\|
  \leq \gamma_s\, \|\tilde{\theta}_t\|
       + \beta_s\, \|n_t\|,
  }
  \label{eq:slam_io}
\end{equation}
where
\begin{equation}
  \gamma_s = L_g\, L_{\theta},
  \qquad
  \beta_s = L_g\, L_y.
  \label{eq:slam_gains}
\end{equation}
Since~\eqref{eq:slam_io} holds pointwise in~$t$, it lifts directly to the $\ell_{\infty}$ norm:
\begin{equation}
  \|w^{s}\|_{\infty}
  \leq \gamma_s\, \|\tilde{\theta}\|_{\infty}
       + \beta_s\, \|n\|_{\infty}.
  \label{eq:slam_io_linf}
\end{equation}

\begin{remark}[Solver-agnostic bound]
\label{rem:solver_agnostic}
The sensitivity~\eqref{eq:slam_io} depends only on the cost function $F_t$ evaluated at the optimum, not on the particular solver used (Gauss--Newton, Levenberg--Marquardt, etc.). Any VSLAM {whose solver reaches the same local optimum of}~\eqref{eq:slam_opt} exhibits the same first-order sensitivity to intrinsic perturbations.
\end{remark}

\begin{remark}[Factors governing $\gamma_s$]
\label{rem:gamma_s}
The gain $\gamma_s$ is small when the bundle-adjustment Hessian is well-conditioned (many observations with good geometric diversity) and the cross-coupling between the VSLAM state and the intrinsics is moderate. Conversely, $\gamma_s$ grows when the VSLAM problem is poorly constrained (e.g., degenerate motion, sparse features).
\end{remark}

\subsection{Closed-Loop Stability via the Small-Gain Theorem}
\label{sec:slam:stability}

We now close the feedback loop and state the main stability result.

\begin{theorem}[Local Stability of the Coupled System (RACE+VSLAM) ]
\label{thm:coupled}
%
Suppose {the uniform information-matrix
and regressor bounds of Section~\ref{sec:slam:gamma2},
the corresponding step-size condition,}
and Assumption~\ref{as:slam_regularity} hold,
and that the loop gain satisfies the small-gain condition
\begin{equation}
  \boxed{K_r \cdot \gamma_s < 1.}
  \label{eq:smallgain_condition}
\end{equation}
%
Then, {while the intrinsic error and the noise remain within the neighborhood of Assumption~\ref{as:slam_regularity}(iv)}, the coupled system (RACE+VSLAM) is input-output stable: both $\|\tilde{\theta}\|_{\infty}$ and $\|w^{s}\|_{\infty}$ are bounded.

\end{theorem}

\begin{proof}
{All $\ell_{\infty}$ norms below are taken over any finite horizon on which the assumptions hold, so they are finite, and the resulting bounds hold for all $t \geq 0$ since they do not depend on the horizon.}
Substituting the SLAM bound~\eqref{eq:slam_io_linf} into the RACE bound~\eqref{eq:race_io}:
\begin{equation}
  \|\tilde{\theta}\|_{\infty}
  \leq C_R
       + K_r \bigl(
         \gamma_s\, \|\tilde{\theta}\|_{\infty}
         + \beta_s\, \|n\|_{\infty}
       \bigr)
       + K_{\nu}\, \|\nu\|_{\infty}.
\end{equation}
Collecting the $\|\tilde{\theta}\|_{\infty}$ terms and rearranging:
\begin{equation}
  (1 - K_r\, \gamma_s)\, \|\tilde{\theta}\|_{\infty}
  \leq C_R
       + K_r\, \beta_s\, \|n\|_{\infty}
       + K_{\nu}\, \|\nu\|_{\infty}.
\end{equation}
Under the small-gain condition $K_r\, \gamma_s < 1$, dividing through yields the closed-loop bound on the calibration error:
\begin{equation}
  \boxed{
  \|\tilde{\theta}\|_{\infty}
  \leq
  \frac{C_R}{1 - K_r\, \gamma_s}
  +
  \frac{K_r\, \beta_s}{1 - K_r\, \gamma_s}\, \|n\|_{\infty}
  +
  \frac{K_{\nu}}{1 - K_r\, \gamma_s}\, \|\nu\|_{\infty}.
  }
  \label{eq:cl_theta}
\end{equation}

Back-substituting~\eqref{eq:cl_theta} into~\eqref{eq:slam_io_linf} and simplifying gives the closed-loop bound on the SLAM output error:
\begin{equation}
  \boxed{
  \|w^{s}\|_{\infty}
  \leq
  \frac{\gamma_s\, C_R}{1 - K_r\, \gamma_s}
  +
  \frac{\beta_s}{1 - K_r\, \gamma_s}\, \|n\|_{\infty}
  +
  \frac{\gamma_s\, K_{\nu}}{1 - K_r\, \gamma_s}\,
  \|\nu\|_{\infty}.
  }
  \label{eq:cl_ws}
\end{equation}
%


Both errors are bounded by affine functions of the initial 
calibration error, the SLAM noise, and the pixel measurement 
noise. {Thus, under the small-gain condition $K_r\gamma_s<1$
and the stated assumptions, the coupled system achieves 
local input-output stability.}
\end{proof}




\subsection{Local Validity}
\label{sec:slam:validity}

The stability guarantee of Theorem~\ref{thm:coupled} is local in the following senses:
\begin{itemize}
\item The VSLAM sensitivity bound~\eqref{eq:slam_io} relies on the implicit function theorem and is valid only within the operating region of Assumption~\ref{as:slam_regularity}(iv).


\item
{
The RACE contraction requires the
instantaneous information matrix to remain
uniformly positive definite,
$H_t\succeq\underline{\lambda}I$,
which is stronger than standard persistent excitation.
This condition may fail under insufficient
feature diversity or degenerate observation geometry.}


\item The analysis does not account for outlier rejection, loop closures, or map reinitialization in the VSLAM system. {The implemented retriangulation and update controls are also outside this analysis.}
\end{itemize}


{We evaluate the coupled system (RACE+VSLAM) experimentally with ORB-SLAM3~\cite{campos2021orb} on publicly available real-world sequences (Section~\ref{sec:exp:slam}).}


\subsection{Practical Implementation}
\label{sec:slam:implementation}


ORB-SLAM3~\cite{campos2021orb} processes the monocular image
stream using the current intrinsic estimate $\hat{\theta}_t$.
The estimated camera-frame landmarks are passed to the RACE
module, which computes the reprojection residual and applies
the adaptive update law~\eqref{eq:update_law}.
The updated intrinsics $\hat{\theta}_{t+1}$ are then used
by VSLAM for subsequent frames. RACE operates as an add-on
module that retriangulates map points following intrinsic
updates. {Notably, no gating mechanism is employed in the experimental implementation, allowing continuous intrinsic
adaptation.} The following considerations are useful when
deploying the coupled system (RACE+VSLAM) in practice.


\textbf{Per-frame updates:} RACE can perform multiple parameter updates on a single frame, or defer updates over several frames, the integration is agnostic to this choice. {In the evaluated implementation, updates are scheduled at a nominal 10\,Hz with up to 200 inner calibration iterations at an update opportunity.} These inner iterations reuse the same correspondences to refine the intrinsic estimate. However, the framework accommodates other modes: multiple iterations per frame to accelerate early convergence, reduced frequency after the intrinsics have stabilized, or on-demand updates triggered by task-specific criteria.


\textbf{Warm-start initialization:} When a rough initial calibration is available from factory defaults or a prior calibration, the coupled system (RACE+VSLAM) can be started directly.  {We emphasize that the convergence result in Remark~\ref{rem:global} applies to the \emph{standalone} RACE (Section~\ref{sec:exp:ablation}) and does not imply that the coupled system can initialize VSLAM under arbitrarily large intrinsic errors. Accordingly, the coupled-system experiments in Section~\ref{sec:exp:slam} consider initial intrinsic perturbations of 0--25\%, as well as mid-flight intrinsic perturbations.}



%% file: manuscript/sections/07_experiments.tex
\section{Experiments}
\label{sec:experiments}

We evaluate RACE in its two operating modes, following the progressive relaxation of assumptions developed in Sections~\ref{sec:race}--\ref{sec:slam}: standalone RACE with known pose and 2D-3D correspondences (Section~\ref{sec:exp:standalone}), and RACE coupled with VSLAM for fully online calibration (Section~\ref{sec:exp:slam}).We further present a unified comparison with state-of-the-art methods (Section~\ref{sec:exp:comparison}) and ablation {studies probing behavior related to the theoretical assumptions} (Section~\ref{sec:exp:ablation}).


\subsection{Experimental Setup}
\label{sec:exp:setup}

\subsubsection{Datasets}

We evaluate on publicly available benchmarks spanning aerial, handheld, automotive, and synthetic settings.

\begin{itemize}
\item \textbf{EuRoC MAV}~\cite{burri2016euroc}: A standard dataset for SLAM and calibration that combines high-frequency stereo imagery from a micro-aerial vehicle with aggressive 6-DoF motion and challenging illumination conditions. We use the left camera in monocular mode on 10 sequences.


\item \textbf{TUM RGB-D}~\cite{sturm2012benchmark}: Handheld indoor sequences captured with a Microsoft Kinect sensor. We evaluate on 8 sequences.



\item \textbf{EuRoC Raw} \cite{burri2016euroc}: The same EuRoC imagery without rectification, so that lens distortion is present and the distortion-augmented estimator of Section~\ref{sec:race:distortion} is exercised. We use 8 sequences.


\item {\textbf{TUM-VI} \cite{schubert2018tumvi}: Handheld visual-inertial sequences from corridor, magistrale, room, and slides environments. Ground-truth trajectories are available throughout the room sequences, whereas the remaining environments provide ground truth only near the beginning and end of each sequence. Section~\ref{sec:exp:slam} defines the ATE evaluation accordingly.}

\end{itemize}

\subsection{Standalone RACE with Known Pose and Correspondences}
\label{sec:exp:standalone}

We first evaluate RACE under Assumptions~\ref{as:corr}--\ref{as:pose}, using ground-truth poses and 2D--3D correspondences. These results isolate the intrinsic estimator's convergence behavior and represent an upper bound on the achievable calibration accuracy, independent of VSLAM errors.


\subsubsection{Metrics}
\label{sec:metrics:standalone}
Following \cite{hagemann2023deep}, we adopt the following metrics:
\begin{itemize}

\item \textbf{Reprojection Error (RE):} The root-mean-square reprojection error is, $\mathrm{RE} \;\triangleq\; \frac{\|\tilde{\mathbf{p}}\|_2}{\sqrt{N}}$, where $\tilde{\mathbf{p}} \in \mathbb{R}^{2N}$ is the stacked pixel residual over $N$ inlier correspondences, measured in pixels.

\item \textbf{Convergence Speed.} We measure how quickly the estimator reduces the reprojection error relative to its initial value~$\mathrm{RE}_0$. For a threshold $\alpha \in \{0.05,\, 0.01\}$, we define the convergence frame $F_{\mathrm{RE},\alpha} = \min\{t : \mathrm{RE}(t) \le \alpha\,\mathrm{RE}_0\}$ and record the corresponding time as $T_{\mathrm{RE},\alpha}$. We report both at $\alpha = 0.05$ (coarse convergence) and $\alpha = 0.01$ (fine calibration), denoted \emph{Frame~RE~5\%}, \emph{Time~RE~5\%}, \emph{Frame~RE~1\%}, and \emph{Time~RE~1\%}.

\item \textbf{Per-Sequence Summary Statistics.} For each sequence we report two complementary accuracy measures:
\begin{itemize}
\item \emph{Min RE}: the minimum reprojection error attained over the sequence, reflecting best-case calibration accuracy.
\item \emph{Avg RE}: the mean reprojection error over all frames after Min reprojection error is first reached, reflecting post-convergence stability.
\end{itemize}

\item We additionally evaluate intrinsic
parameter estimation accuracy using the Intrinsic
Parameter Error (IPE), defined as, $\mathrm{IPE}(t)=
\left\|\hat{\theta}_t-\theta^\star\right\|_2$, {where $\hat{\theta}_t$ and
$\theta^\star$ denote the estimated and reference
camera intrinsic parameters, respectively.
IPE is reported in pixels (px), with lower
values indicating more accurate intrinsic recovery.}

\item \textbf{Cross-Sequence Aggregation.} When summarizing across all sequences in a dataset, we report the global minimum (Global-Min), average (Global-Avg), and median (Global-Med). These values are highlighted in Table~\ref{tab:euroc_standalone}, \ref{tab:tum_standalone} and \ref{tab:euroc_raw}.


\item \textbf{Computational Cost.} Average per-frame processing time (ms) of the RACE update, measured on a single CPU core.

\end{itemize}

Unless otherwise noted, intrinsic parameters are initialized with a~$25\%$ offset above ground truth.

\begin{table*}[t]
\centering
\footnotesize
\setlength{\tabcolsep}{4pt}
\caption{\normalfont Standalone RACE calibration on EuRoC MAV. Ground-truth intrinsics: $(f_x, f_y, c_x, c_y) = (458.7,\; 457.3,\; 367.2,\; 248.4)$. Values used for baseline comparison (Table~\ref{tab:comparison}) are highlighted.}
\label{tab:euroc_standalone}
\begin{tabular}{@{}l|cccccccccc|c|c|c@{}}
\toprule
Metric & MH\_01 & MH\_02 & MH\_03 & MH\_05
& V1-01 & V1-02 & V1-03 & V2-01 & V2-02 & V2-03
& Global-Min & Global-Avg & Global-Med \\
\midrule
Frame RE 5\%
& 70 & 64 & 118 & 125 & 190 & 168 & 261 & 268 & 190 & 305
& 64 & 170.7 & 168 \\
Time RE 5\% (s)
& 3.50 & 3.20 & 5.90 & 6.25 & 9.50 & 8.40 & 13.05
& 13.40 & 9.50 & 15.25
& 3.20 & 8.54 & 8.40 \\
Frame RE 1\%
& 149 & 124 & 273 & 243 & 241 & 253 & 460 & 411 & 421 & 620
& 124 & 311.5 & 253 \\
Time RE 1\% (s)
& 7.45 & 6.20 & 13.65 & 12.15 & 12.05 & 12.65 & 23.00
& 20.55 & 21.05 & 31.30
& 6.20 & 15.60 & 12.65 \\
Min RE (px)
& 0.01 & 0.02 & 0.02 & 0.03 & 0.03 & 0.11 & 0.02
& 0.01 & 0.02 & 0.07
&  \cellcolor{gray!20}\underline{\textbf{0.01}} & 0.04 & 0.02 \\
Avg RE (px)
& 0.43 & 0.43 & 0.41 & 0.44 & 0.42 & 0.40 & 0.41
& 0.42 & 0.42 & 0.43
& 0.40 & 0.42 & \cellcolor{gray!20}\underline{\textbf{0.42}} \\
Compute (ms)
& 9.97 & 10.15 & 9.00 & 7.68 & 8.32 & 5.99 & 4.48
& 8.40 & 7.78 & 5.41
& 4.48 & 7.68 & 7.78 \\
\bottomrule
\end{tabular}
\end{table*}

\begin{table*}[t]
\centering
\small
\setlength{\tabcolsep}{4pt}
\caption{\normalfont Standalone RACE calibration on TUM RGB-D. Ground-truth intrinsics: $(f_x, f_y, c_x, c_y) = (517.3,\; 516.5,\; 318.6,\; 255.3)$. Values used for baseline comparison (Table~\ref{tab:comparison}) are highlighted.}
\label{tab:tum_standalone}
\begin{tabular}{@{}l|cccccccc|c|c|c@{}}
\toprule
Metric & desk & desk2 & floor & room & xyz & rpy
& plant & teddy & Global-Min & Global-Avg & Global-Med \\
\midrule
Frame RE 5\%
 & 131 & 204 & 80 & 188 & 108 & 312 & 136 & 126
& 80 & 169.6 & 136 \\
Time RE 5\% (s)
 & 4.37 & 6.80 & 2.66 & 6.27 & 3.60 & 10.40
& 4.53 & 4.26
& 2.66 & 5.66 & 4.53 \\
Frame RE 1\%
& 301 & 483 & 192 & 441 & 240 & 610 & 296 & 271
& 192 & 384 & 301 \\
Time RE 1\% (s)
 & 10.04 & 16.10 & 6.40 & 14.70 & 8.00 & 20.33
& 9.87 & 9.02
& 6.40 & 12.80 & 10.04 \\
Min RE (px)
 & 0.11 & 0.30 & 0.08 & 0.12 & 0.10
& 0.46 & 0.12 & 0.10
& \cellcolor{gray!20}\underline{\textbf{0.08}} & 0.22 & 0.12 \\
Avg RE (px)
& 0.42 & 0.42 & 0.40 & 0.47 & 0.44 & 0.43
& 0.45 & 0.46
& 0.40 & 0.44 & \cellcolor{gray!20}\underline{\textbf{0.44}} \\
Compute (ms)
& 11.27 & 10.02 & 12.14 & 10.35 & 12.11 & 9.31
& 10.86 & 10.23
& 9.31 & 10.78 & 10.6 \\
\bottomrule
\end{tabular}
\end{table*}


\begin{table*}[t]
\centering
\small
\setlength{\tabcolsep}{4pt}
\caption{\normalfont Standalone RACE on EuRoC Raw (distortion). Values used for baseline comparison (Table~\ref{tab:comparison}) are highlighted.}
\label{tab:euroc_raw}
\begin{tabular}{@{}l|cccccccc|c|c|c@{}}
\toprule
Metric & MH\_01 & MH\_02 & MH\_03 & MH\_04 & MH\_05
& V1--01 & V2--01 & V2--02 &  Global-Min &  Global-Avg &  Global-Med \\
\midrule
Frame RE 5\%
& 275 & 256 & 367 & 465 & 425 & 319 & 493 & 460
& 256 & 382.5 & 396.0 \\
Time RE 5\% (s)
& 13.75 & 12.80 & 18.35 & 23.25 & 21.25 & 15.95
& 24.65 & 23.00
& 12.80 & 19.12 & 19.80 \\
Frame RE 1\%
& 1816 & 1747 & 2018 & 2063 & 1801 & 2569 & 1673 & 1768
& 1673 & 1931.9 & 1808.5 \\
Time RE 1\% (s)
& 90.80 & 87.35 & 100.90 & 103.15 & 90.05 & 128.45
& 83.65 & 88.40
& 83.65 & 96.59 & 90.42 \\
Min RE (px)
& 0.34 & 0.36 & 0.29 & 0.29 & 0.39 & 0.34
& 0.39 & 0.36
& \cellcolor{gray!20}\underline{\textbf{0.29}} & 0.35 & 0.35 \\
Avg RE (px)
& 0.47 & 0.41 & 0.46 & 0.41 & 0.39 & 0.41 & 0.42 & 0.42
& 0.39 & 0.43 & \cellcolor{gray!20}\underline{\textbf{0.42}} \\
Compute (ms)
& 4.52 & 4.47 & 7.32 & 4.34 & 7.22 & 7.55 & 4.48 & 4.75
& 4.34 & 5.59 & 4.63 \\
\bottomrule
\end{tabular}
\end{table*}

\subsubsection{Calibration Accuracy}


On EuRoC (Table \ref{tab:euroc_standalone}), RACE reduces the reprojection error to 5\% of its initial value in a median of 8.4\,s (168 frames) and reaches the 1\% threshold in 12.7\,s (253 frames), with a Global-Avg of 0.42\,px and a Global-Min of 0.01\,px. The estimator never diverges across all 10 sequences and runs in real time at 7.8\,ms per frame on a single CPU core.

On TUM RGB-D (Table \ref{tab:tum_standalone}), convergence is faster (4.5\,s to the 5\% threshold) owing to richer indoor texture, achieving a Global-Med of 0.44\,px and Global-Min of 0.08\,px. Runtime remains real-time at {10.78 ms per frame}. RACE successfully calibrates all {eight} sequences without failure.




On EuRoC Raw (Table~\ref{tab:euroc_raw}), including distortion slows convergence by $\times 2.4$ (8.4 s to 19.8 s for the 5\% threshold),{consistent with the increased
complexity of the distortion-aware estimation problem,}
but the estimator remains stable and achieves the same
post-convergence Global-Med (0.42 px). The Global-Min {increases} from 0.01 px to 0.29 px, {which may partly reflect residual errors from unmodeled higher-order distortion terms.}

To further assess the accuracy of standalone RACE,
Table~\ref{tab:euroc_intrinsics_me} reports the estimated
intrinsic parameters and their final Intrinsic Parameter
Error (IPE), using EuRoC MAV as a representative dataset.
The results demonstrate close agreement with the reference
values. 


\begin{table}[t]
\centering
\small
\caption{\normalfont Intrinsics estimated by standalone RACE on
EuRoC MAV and parameter errors relative to reference values.}
\label{tab:euroc_intrinsics_me}
\begin{tabular*}{\columnwidth}{@{\extracolsep{\fill}}lccccc@{}}
\toprule
EuRoC & $f_x$ & $f_y$ & $c_x$ & $c_y$ & IPE (px) \\
\midrule
Reference & 458.7 & 457.3 & 367.2 & 248.4 & --- \\
\midrule
MH\_01 & 458.7 & 457.4 & 367.3 & 248.4 & 0.14 \\
MH\_02 & 458.7 & 457.3 & 366.7 & 248.0 & 0.64 \\
MH\_03 & 458.7 & 457.3 & 367.2 & 248.4 & 0.00 \\
MH\_04 & 458.7 & 457.2 & 367.2 & 248.4 & 0.10 \\
MH\_05 & 458.7 & 457.2 & 367.1 & 248.3 & 0.17 \\
V1\_01 & 458.6 & 457.3 & 367.2 & 248.4 & 0.10 \\
V1\_02 & 458.6 & 457.2 & 367.1 & 248.5 & 0.20 \\
V1\_03 & 458.7 & 457.1 & 367.2 & 248.4 & 0.20 \\
V2\_01 & 458.7 & 457.3 & 367.2 & 248.4 & 0.00 \\
V2\_02 & 458.7 & 457.3 & 367.2 & 248.4 & 0.00 \\
V2\_03 & 458.6 & 457.4 & 367.1 & 248.6 & 0.26 \\
\midrule
Median & & & & & \textbf{0.14} \\
\bottomrule
\end{tabular*}
\end{table}

\subsection{Comparison with the State of the Art}
\label{sec:exp:comparison}

\textbf{Baselines:} We compare RACE against four representative calibration methods spanning batch, classical, and learning-based paradigms. Unlike these target-free baselines, which
estimate camera parameters from images or video while
recovering or optimizing scene geometry, standalone RACE
assumes known camera pose and 2D-3D correspondences. COLMAP~\cite{schonberger2016structure} with default SIFT features (COLMAP+NV) and COLMAP with SuperPoint \cite{detone2018superpoint} and SuperGlue \cite{sarlin2020superglue} (COLMAP+SP+SG) are structure-from-motion pipelines that estimate intrinsics by jointly optimizing camera parameters and 3D structure from the full image set in a single batch. SelfSup-Calib~\cite{fang2022self} is a self-supervised method that learns to predict intrinsics from video. DroidCalib~\cite{hagemann2023deep} optimizes intrinsics end-to-end through a differentiable bundle adjustment layer trained on video sequences. Both learning-based methods require GPU training and inference, whereas RACE operates on a single CPU core with no training phase.


\begin{figure}[t]
  \centering
  \includegraphics[width=\columnwidth]{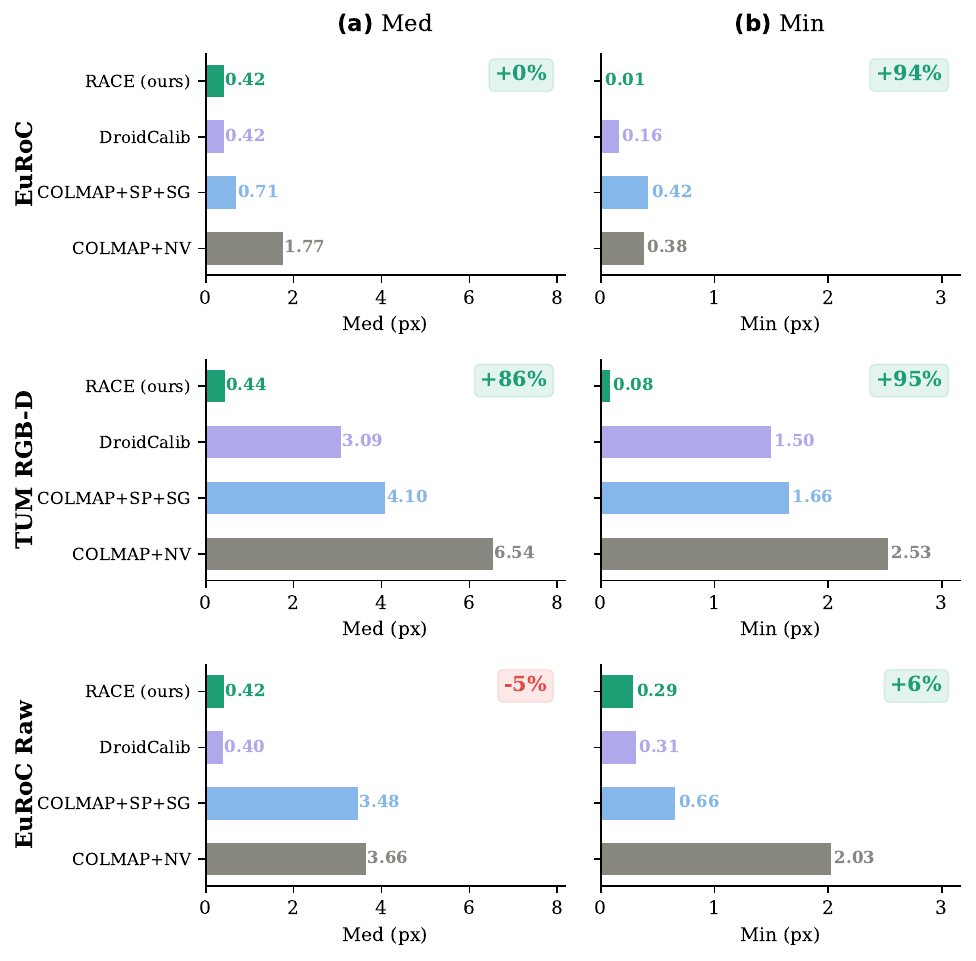}
\caption{Reported standalone calibration results on three real-world datasets. Left: median reprojection error across sequences. Right: the best-sequence minimum. The percentage labels compare RACE with DroidCalib using these reported values. Unlike standalone RACE, the compared
methods do not assume known camera poses and 2D-3D
correspondences.}
  \label{fig:comparison}
\end{figure}

\textbf{Results:} Table~\ref{tab:comparison} and Fig.~\ref{fig:comparison} present a comparative evaluation on three real-world datasets, reporting Global-Med and Global-Min. On EuRoC, RACE matches DroidCalib’s Global-Med
(0.42 px) while reducing Global-Min by 94\% (0.01 px vs. 0.16 px) the lowest reprojection error reported on this bench-mark. On TUM RGB-D, the improvement is most pronounced: Global-Med drops by 86\% (0.44 px vs. 3.09 px) and Global-
Min by 95\% (0.08 px vs. 1.50 px). On EuRoC Raw, RACE and DroidCalib achieve comparable Global-Med (0.42 px vs. 0.40 px), with RACE obtaining a slightly lower Global-Min (0.29 px vs. 0.31 px).

The  standalone RACE implementation takes about 8.5 ms per frame on one CPU core. The other methods have different training, hardware, and runtime protocols Table~\ref{tab:comparison}. This makes RACE uniquely suited for integration in robotic platforms with minimal computational overhead.  




\begin{table*}[t]
\centering
\caption{\normalfont{Standalone calibration reprojection error (RE px) on EuRoC, TUM RGB-D, and EuRoC Raw. The comparison values for other methods follow \cite{hagemann2023deep}. Unlike standalone RACE, the compared methods do not assume known camera poses and 2D-3D correspondences. $^\ast$ denotes an OpenCV camera model with two radial terms. $^{\ast\ast}$ denotes a unified camera model.}} 
\label{tab:comparison}
\begin{tabular}{l|l| cc | cc | cc}
\toprule
& 
  & \multicolumn{2}{c}{EuRoC}
  & \multicolumn{2}{c}{TUM RGB-D}
  & \multicolumn{2}{c}{EuRoC Raw} \\
\cmidrule(lr){3-4} \cmidrule(lr){5-6}
\cmidrule(lr){7-8} 
Method & Type 
& Global-Avg & Global-Min
& Global-Avg & Global-Min
& Global-Avg & Global-Min \\
\midrule
COLMAP + NV
& Batch 
& 1.77 & 0.38
& 6.54 & 2.53
& 3.66$^\ast$ & 2.03$^\ast$ \\
COLMAP + SP + SG
& Batch 
& 0.71 & 0.42
& 4.10 & 1.66
& 3.48$^\ast$ & 0.66$^\ast$ \\
SelfSup-Calib
& Learning 
& 27.6 & 14.0
& 29.7 & 17.6
& 10.8$^{\ast\ast}$ & 1.63$^{\ast\ast}$ \\
DroidCalib
& Learning 
& 0.42 & 0.16
& 3.09 & 1.50
& \cellcolor{gray!20}\underline{{\textbf{0.40}}}$^{\ast\ast}$ & 0.31$^{\ast\ast}$ \\
\midrule
RACE (Standalone)
& Adaptive
& \cellcolor{gray!20}\underline{\textbf{0.42}}  & \cellcolor{gray!20}\underline{\textbf{0.01}} 
& \cellcolor{gray!20}\underline{\textbf{0.44}}  & \cellcolor{gray!20}\underline{\textbf{0.08}} 
& 0.42 & \cellcolor{gray!20}\underline{\textbf{0.29}} \\

\bottomrule
\end{tabular}
\end{table*}

\subsection{Ablation Studies}
\label{sec:exp:ablation}

We conduct ablations on EuRoC to examine behavior under initial offsets, image noise, drift, and reduced feature availability. Each ablation varies one factor while keeping the others fixed.



\begin{figure}[t]
  \centering
  \figC{\includegraphics[width=0.85\columnwidth]{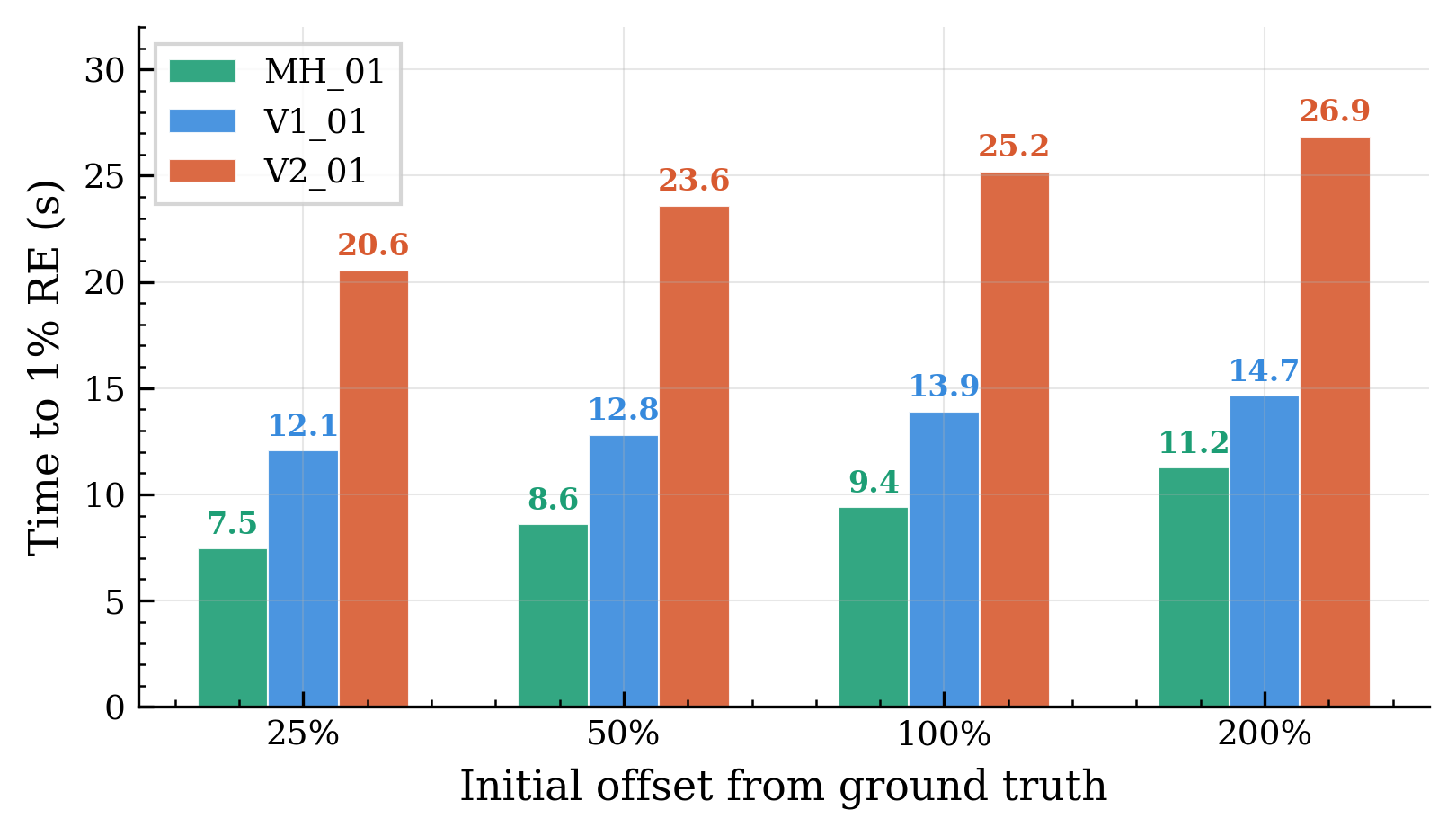}}
  \caption{Time to 1\% RE under initial offsets of
  25\%-200\% on three EuRoC sequences. Convergence time
  scales modestly with offset magnitude, confirming the
  global convergence guarantee of Theorem~\ref{thm:noisefree}.}
  \label{fig:offset_sensitivity}
\end{figure}

\begin{figure}
    \centering
    \figC{\includegraphics[width=0.85\columnwidth,trim={8cm 1cm 8cm 0.5cm},clip]{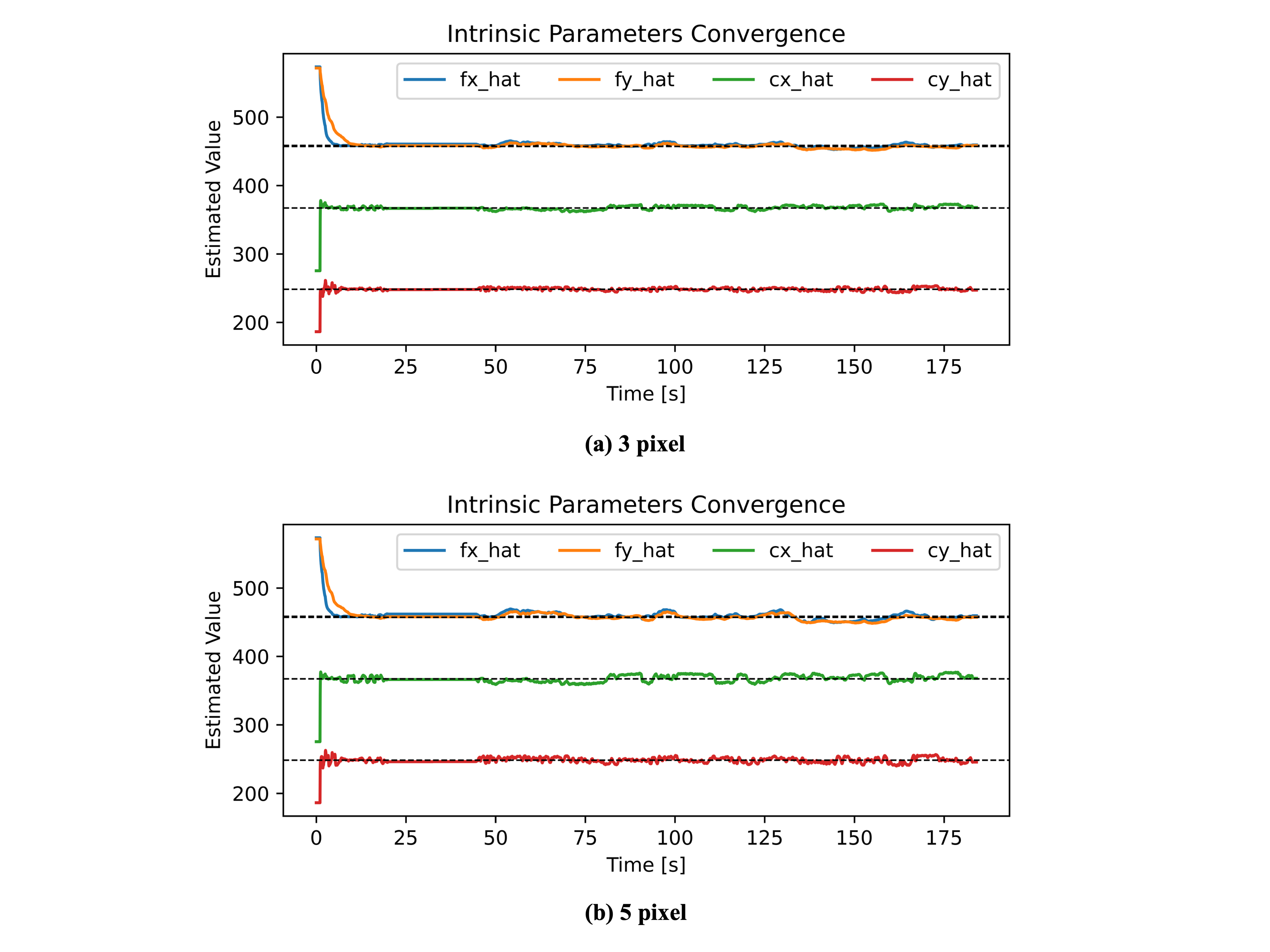}}
    \caption{Measurement-noise robustness on EuRoC MAV
    (MH\_01). We inject continuous zero-mean Gaussian noise
    with $\sigma \in \{3,\,5\}$\,px into feature
    coordinates. Despite continuous noise, RACE keeps error
    fluctuations within bounded values and never diverges.
    The increase in the ultimate error bound scales with
    the noise magnitude, confirming the GUUB guarantee of
    Theorem~\ref{thm:noise}.}
    \label{fig:MH_01_noise_robustness}
\end{figure}

\begin{figure}[t]
\centering
{\includegraphics[width=\columnwidth]{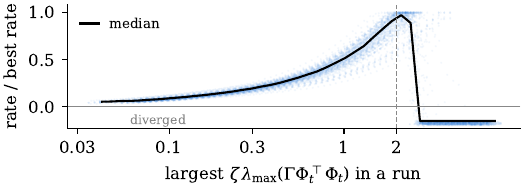}}
\caption{{Normalized error decay rate versus the largest left-hand side of~\eqref{eq:step_condition} in a run.} {The solid line denotes the median, the dashed line marks {the limit of 2}, and negative rates indicate divergence.}}
\label{fig:gain_study}
\end{figure}
\begin{figure}
    \centering
    \figC{\includegraphics[width=\columnwidth,trim={0cm 3.6cm 0cm 2cm},clip]{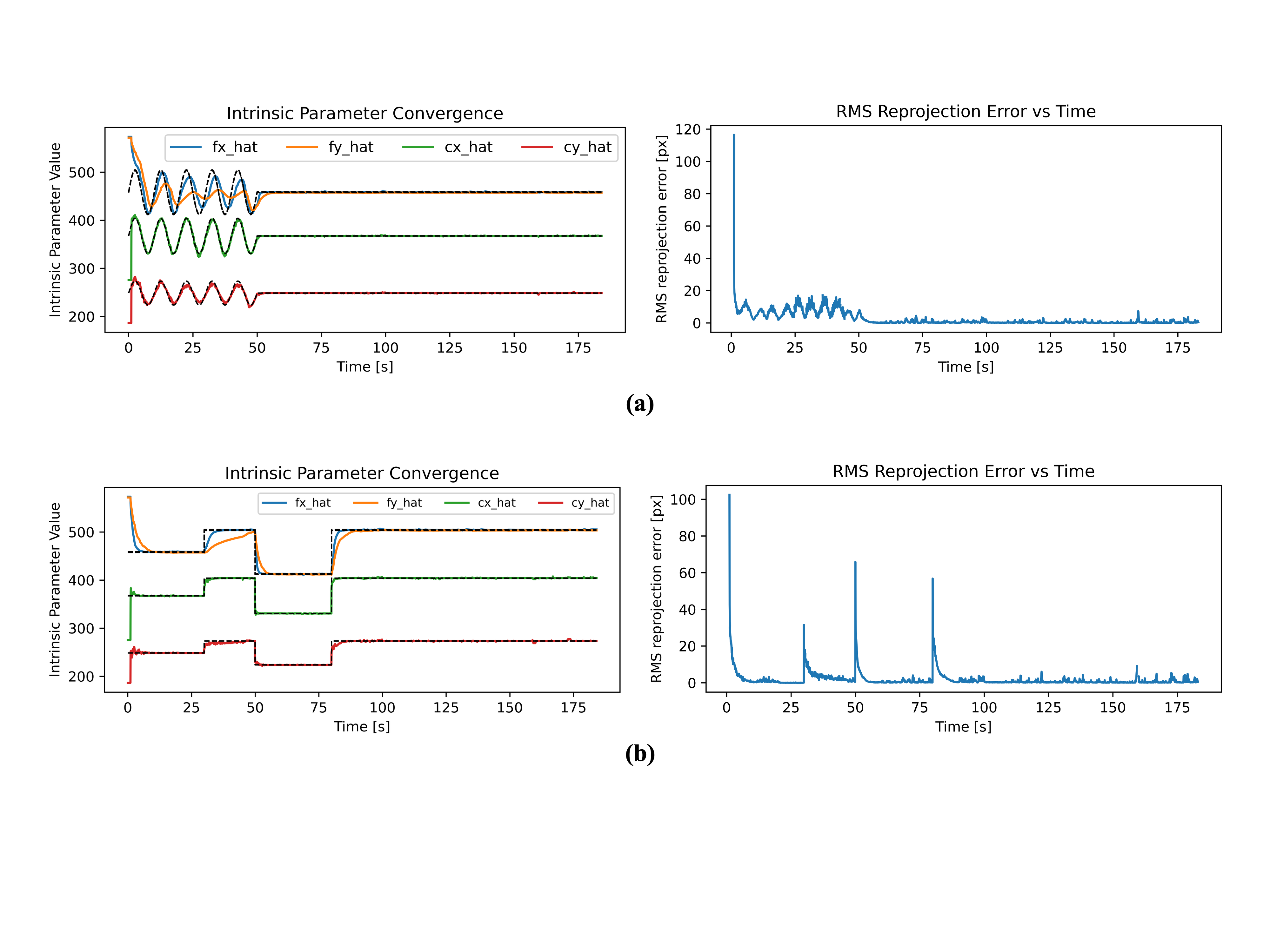}}
    \caption{Drift robustness on EuRoC MAV (MH\_01) with
    25\% initial offset.
    \textbf{(a)-Top} Thermal drift, a sinusoidal
    perturbation with amplitude
    $A_{\mathrm{therm}} = 10\%$ and period
    $T_{\mathrm{therm}} = 10\,$s is applied to all
    intrinsics. RACE continuously tracks the drifting
    ground truth (dashed) and maintains sub-pixel RMS~RE
    throughout.
    \textbf{(b)-Bottom:}Plateau drift, step changes of
    10\% are applied to all intrinsics at
    $t = \{30,\,50,\,80\}\,$s. Each jump produces a
    transient spike in reprojection error, but RACE
    reconverges to the new true values within 5--10
    frames. }
    \label{fig:drift_robustness}
\end{figure}
\begin{figure}[t]
  \centering
  \includegraphics[width=\columnwidth, trim={0cm 0.5cm 0cm 1cm}]{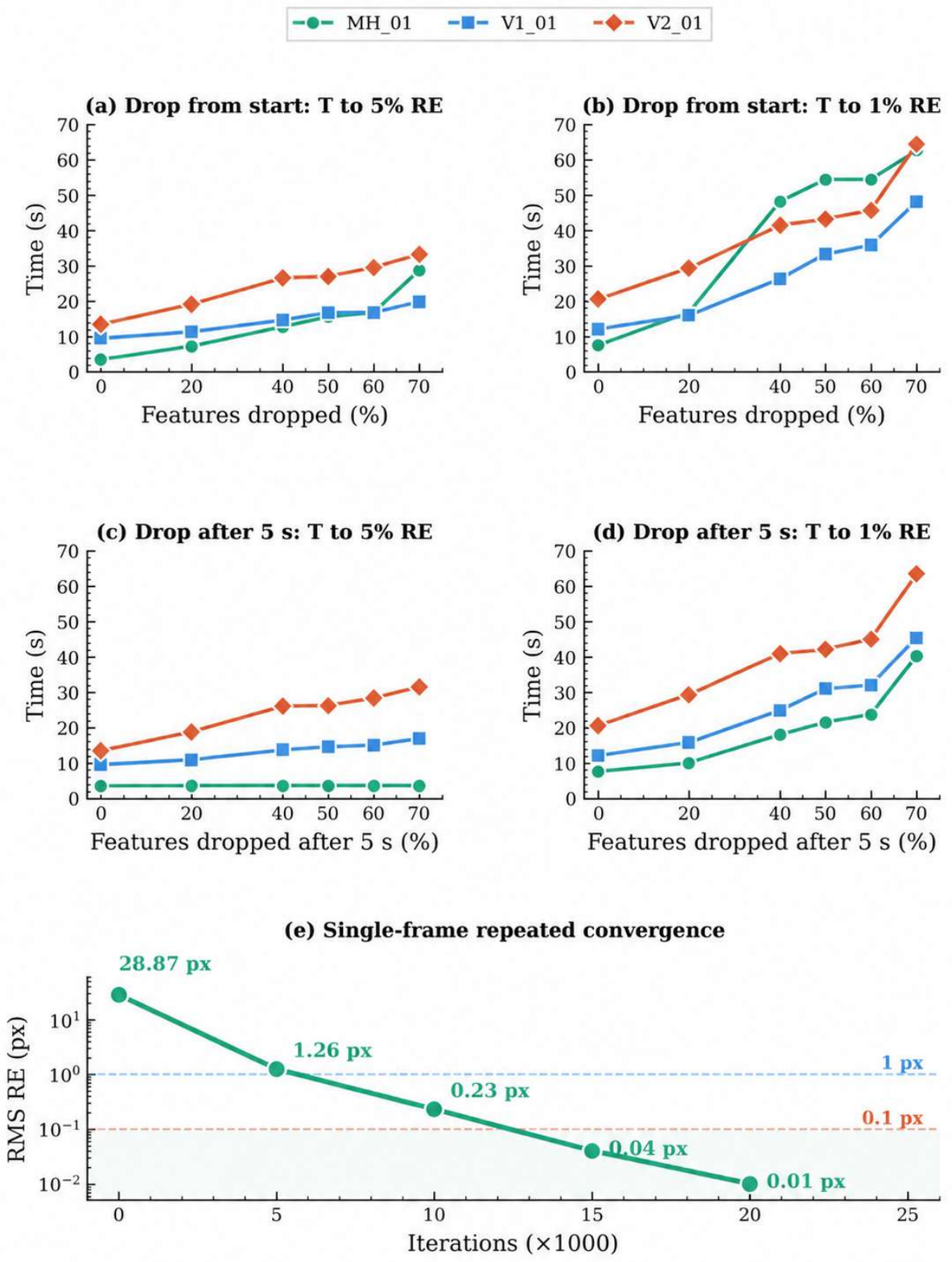}
  \caption{PE robustness ablations on three EuRoC sequences.
  (a-b)~Features randomly dropped from the first frame:
  convergence time increases but RACE remains stable up to
  70\% feature loss. (c-d)~Features dropped after 5\,s. (e)~Single-frame repeated convergence on EuRoC MH\_01:
  RMS~RE drops three orders of magnitude, confirming that a
  static observation with sufficient PE guarantees
  convergence.}
  \label{fig:pe_robustness}
\end{figure}

\begin{itemize}

\item {\textbf{\textit{Initial-Offset Sensitivity:}} Theorem~\ref{thm:noisefree} To validate the global asymptotic stability and convergence guarantee, we initialize intrinsics with offsets of
\{25\%, 50\%, 100\%, and 200\%\} above nominal values. As
shown in Fig. \ref{fig:offset_sensitivity}, even under such severe perturbations, RACE converges to the true parameters with only a modest increase in convergence time. Even at a 200\% offset, the 1\% threshold is reached within 27 s on the most challenging sequence. This confirms the global
convergence property of Theorem~\ref{thm:noisefree}, and demonstrates that RACE can recover from severe miscalibration up to three-fold errors or more without manual reinitialization.}

\item {\textbf{\textit{Noise Robustness:}} (Theorem~\ref{thm:noise}) To evaluate the effect of continuous pixel-level noise, we initialize RACE with a 25\% intrinsic offset and inject zero-mean Gaussian pixel noise with standard deviations 3 and 5\,px into the detected feature coordinates on MH\_01, see Fig. \ref{fig:MH_01_noise_robustness}. The noisy runs closely track the noise-free baseline, with a minor steady-state bias consistent with the GUUB guarantee of Theorem \ref{thm:noise}. The observed error fluctuations
remain bounded under increasing measurement noise,
consistent with the robustness behavior predicted
by the theoretical analysis.}



\item {\textbf{\textit{Drift Robustness:}}} We evaluate RACE under long-horizon disturbances that arise in practice but are difficult to summarize in tables. We analyze two scenarios:
\begin{enumerate}
\item \emph{Thermal Drift}, modeling gradual sinusoidal changes in intrinsics due to heating. ${\theta}_t = {\theta}_0 \cdot \bigl(1 + A_{\text{therm}} \sin(2\pi t / T_{\text{therm}})\bigr)$, where ${\theta}_0$ is the ground truth intrinsic parameters. We consider a range of amplitude \( A_{\text{therm}} = \{10\}\,\%\) and $T_{\text{therm}} = 10 s$ as the drift period, and 25\% initial intrinsic parameters offset, see Fig.~\ref{fig:drift_robustness}(a), top. RACE continuously tracks the drifting ground truth, maintaining sub-pixel RMS RE throughout the drift.

\item \emph{Plateau Drift}, representing abrupt step changes from shocks or hardware adjustments. To emulate this, we apply step changes of \{10\%\} to all intrinsics at \(t=\{30,50,80\}\,\mathrm{s}\), on top of a 25\% initial offset, see Fig.~\ref{fig:drift_robustness}(b), bottom.  Each jump produces a transient spike in reprojection error, but RACE reconverges to the new true values within 5-10 frames.

\end{enumerate}

Across all cases, RACE remains stable and consistently reconverges, maintaining sub-pixel reprojection error
even under compounded disturbances. 
These experiments {demonstrate bounded tracking under
gradual intrinsic variations and rapid empirical
recovery from abrupt parameter changes,}
highlighting the suitability of RACE for
long-duration, real-world deployments.

\item \textbf{PE violation and feature dropout:} We evaluate RACE under three progressively harsher degradations of the persistent excitation condition, summarized in  Fig.~\ref{fig:pe_robustness}.

First, we randomly discard 20\% to 70\% of detected features from the first frame onward, simulating poor feature initialization or sparse texture (Fig.~\ref{fig:pe_robustness}a-b).  RACE
converges without divergence in all cases. Convergence
time degrades gracefully: at 70\% dropout, the 1\% RE
threshold is reached within 65 s on the most challenging
sequence (V2 01). This demonstrate high tolerance to
feature sparsity.




To stress-test further, we performed a more aggressive
experiment where 20\% to 90\% of features were randomly dropped per frame starting 5 seconds into each sequence, emulating severe and inconsistent tracking conditions (Fig. \ref{fig:pe_robustness} c-d). The 1\% threshold is delayed but
always reached, demonstrating robustness to sudden mid-
sequence feature loss.

Third, we evaluate under maximally degenerate excitation by feeding a single fixed 2D-3D correspondence set repeatedly over 25\,000 iterations (Fig.~\ref{fig:pe_robustness}(e)). Even with no camera motion, the RMS reprojection error drops three orders of magnitude, from 28.87\,px to below 0.01\,px. This confirms that camera motion is not required for convergence when the fixed correspondence geometry itself provides sufficient persistent excitation.


\item {\textbf{\textit{Adaptation Gain:}} 
To investigate the effect of the gain on convergence  and stability, we scale $\Gamma = s\,\Gamma_0$, where  $\Gamma_0 = \mathrm{diag}(0.01, 0.01, 0.02, 0.02)$.
We evaluate different scaling factors $s$ on the EuRoC 
sequence MH\_01, with intrinsics initialized at 25\% 
above their ground-truth values.
{Fig.~\ref{fig:gain_study} tests the step-size condition~\eqref{eq:step_condition}.} Increasing the  gain generally accelerates convergence, whereas 
excessively large gains can lead to divergence 
(Fig.~\ref{fig:gain_study}). None of the runs satisfying {\eqref{eq:step_condition}} at every frame exhibited divergence, consistent with {this} condition. Unless otherwise 
specified, all standalone RACE experiments use the fixed 
gain matrix $\Gamma_0$.}

\end{itemize}

\subsection{RACE Coupled with Visual-SLAM}
\label{sec:exp:slam}

\setlength{\fboxsep}{0.5pt}
\newcommand{\best}[1]{%
    \colorbox{gray!25}{\underline{#1}}%
}

\begin{table}[t]
\centering
\caption{EuRoC: initial and mid-flight Baseline/Coupled system absolute ATE (m) over seven sequences. The lower ATE within each pair is underlined and highlighted in gray.}
\label{tab:oeuroc_init_10s}
{\tiny
\setlength{\tabcolsep}{1.15pt}
\renewcommand{\arraystretch}{1.06}
\resizebox{\columnwidth}{!}{%
\begin{tabular}{@{}l|c|c|c|c|c|c@{}}
\toprule
Sequence & Case & 5\% & 10\% & 15\% & 20\% & 25\% \\
\midrule

MH\_01\_easy &
\shortstack{Init\\10 s} &
\shortstack{\best{0.017}/0.018\\\best{0.011}/0.060} &
\shortstack{\best{0.030}/0.033\\\best{0.080}/0.081} &
\shortstack{0.052/\best{0.043}\\\best{0.026}/0.104} &
\shortstack{\best{0.053}/0.057\\\best{0.044}/0.145} &
\shortstack{0.057/\best{0.056}\\0.129/\best{0.043}} \\
\midrule

MH\_02\_easy &
\shortstack{Init\\10 s} &
\shortstack{\best{0.022}/0.023\\0.143/\best{0.022}} &
\shortstack{0.061/\best{0.052}\\\best{0.047}/0.053} &
\shortstack{0.091/\best{0.085}\\\best{0.032}/0.044} &
\shortstack{0.131/\best{0.127}\\0.524/\best{0.043}} &
\shortstack{\best{0.158}/0.185\\\best{0.069}/0.073} \\
\midrule

MH\_03\_medium &
\shortstack{Init\\10 s} &
\shortstack{0.212/\best{0.199}\\1.960/\best{0.220}} &
\shortstack{0.368/\best{0.341}\\\best{0.348}/0.378} &
\shortstack{\best{0.462}/0.485\\\best{0.468}/0.472} &
\shortstack{\best{0.567}/0.572\\0.594/\best{0.317}} &
\shortstack{\best{0.696}/0.705\\0.740/\best{0.385}} \\
\midrule

MH\_05\_difficult &
\shortstack{Init\\10 s} &
\shortstack{\best{0.751}/0.756\\0.817/\best{0.741}} &
\shortstack{1.481/\best{1.431}\\1.509/\best{1.370}} &
\shortstack{2.083/\best{1.986}\\\best{1.369}/1.721} &
\shortstack{2.466/\best{2.413}\\\best{2.419}/2.820} &
\shortstack{\best{2.682}/2.781\\2.899/\best{2.777}} \\
\midrule

V1\_01\_easy &
\shortstack{Init\\10 s} &
\shortstack{0.073/\best{0.068}\\0.110/\best{0.105}} &
\shortstack{\best{0.099}/0.129\\0.135/\best{0.131}} &
\shortstack{0.153/\best{0.135}\\0.156/\best{0.151}} &
\shortstack{0.203/\best{0.199}\\0.202/\best{0.193}} &
\shortstack{0.265/\best{0.245}\\0.245/\best{0.238}} \\
\midrule

V1\_02\_medium &
\shortstack{Init\\10 s} &
\shortstack{0.310/\best{0.231}\\0.230/\best{0.153}} &
\shortstack{1.083/\best{0.383}\\0.540/\best{0.433}} &
\shortstack{\best{0.622}/0.633\\\best{0.541}/0.606} &
\shortstack{1.593/\best{0.639}\\0.816/\best{0.645}} &
\shortstack{\best{0.676}/0.827\\\best{0.655}/0.738} \\
\midrule

V1\_03\_difficult &
\shortstack{Init\\10 s} &
\shortstack{0.226/\best{0.172}\\\best{0.155}/0.184} &
\shortstack{0.378/\best{0.315}\\\best{0.278}/0.507} &
\shortstack{\best{0.442}/0.507\\0.471/\best{0.350}} &
\shortstack{0.564/\best{0.431}\\\best{0.429}/0.444} &
\shortstack{\best{0.488}/0.514\\1.277/\best{0.346}} \\

\midrule

Median ($\widetilde{\mathrm{B}}_{\mathrm{p}}/\widetilde{\mathrm{R}}_{\mathrm{p}}$) &
\shortstack{Init\\10 s} &
\shortstack{0.212/\best{0.172}\\0.155/\best{0.153}} &
\shortstack{0.368/\best{0.315}\\\best{0.278}/0.378} &
\shortstack{\best{0.442}/0.485\\0.468/\best{0.350}} &
\shortstack{0.564/\best{0.431}\\0.524/\best{0.317}} &
\shortstack{\best{0.488}/0.514\\0.655/\best{0.346}} \\

\bottomrule
\end{tabular}%
}
}
\end{table}

\begin{figure}[t]
    \centering
    \includegraphics[width=\columnwidth]{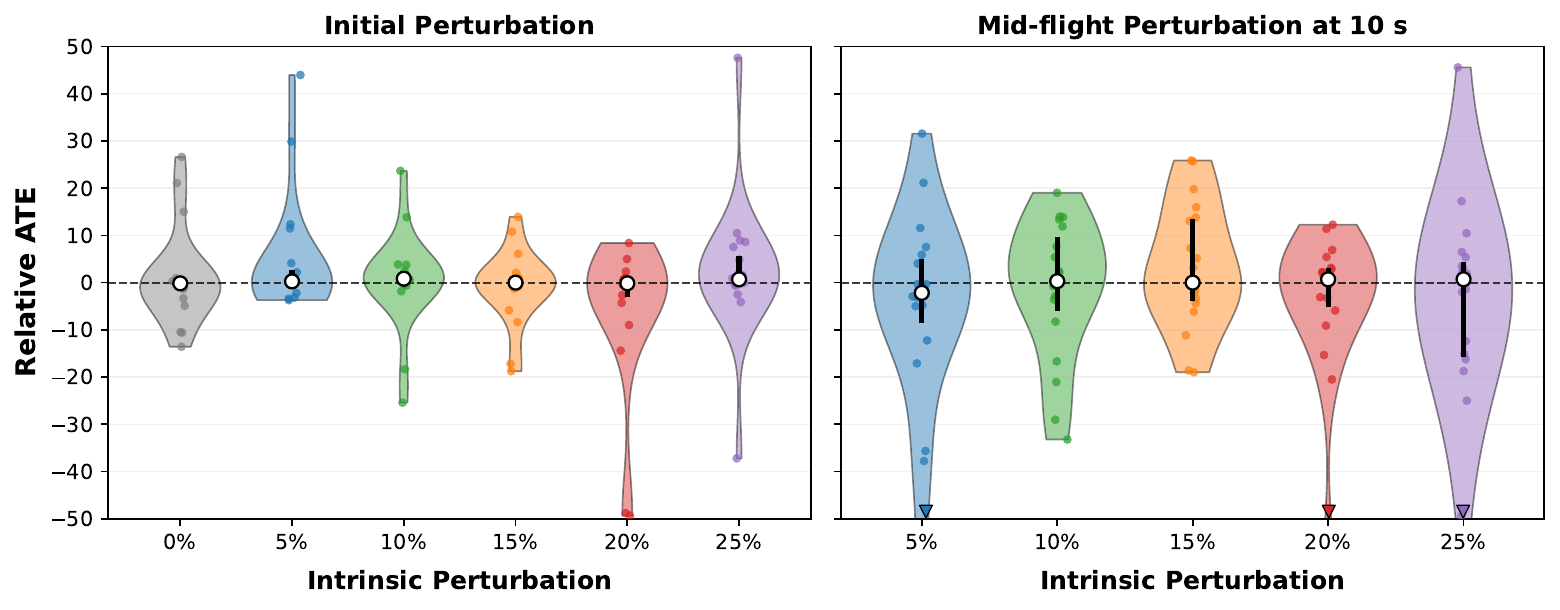}
    \caption{TUM-VI sequence-level relative ATE change under initial and mid-flight intrinsic perturbations. White circles denote the median and vertical black lines denote the interquartile range. For visualization, the y-axis is limited to $[-50,50]\%$. All statistics reported in Table \ref{tab:vslam_summary_transposed} are computed using the full, unclipped data.}
    \label{fig:tumvi_violin}
\end{figure}

\begin{table}[t]
\centering
\normalsize
\captionsetup{font=small}
\caption{Median trajectory ATE (m) under initial and mid-flight intrinsic
perturbations. $\Delta_{\mathrm{med}}
=100(\widetilde{\mathrm{B}}_{\mathrm{p}}
-\widetilde{\mathrm{R}}_{\mathrm{p}})
 /\widetilde{\mathrm{B}}_{\mathrm{p}}$.
Positive values indicate lower median ATE with RACE+VSLAM.}
\label{tab:vslam_summary_transposed}

\scriptsize
\setlength{\tabcolsep}{3.5pt}
\renewcommand{\arraystretch}{1.08}

\begin{tabular}{@{}l|l|cccccc@{}}
\toprule
Dataset [runs] & Metric & 0\% & 5\% & 10\% & 15\% & 20\% & 25\% \\
\midrule

\multicolumn{8}{c}{\textit{Initial perturbation}} \\
\midrule

\multirow{3}{*}{EuRoC [252]}
& Baseline ATE
& 0.037 & 0.212 & 0.368 & \underline{0.442} & 0.564 & \underline{0.488} \\

& Coupled ATE
& \underline{0.034} & \underline{0.172} & \underline{0.315}
& 0.485 & \underline{0.431} & 0.514 \\

& \cellcolor{gray!15}$\Delta_{\mathrm{med}}$ (\%)
& \cellcolor{gray!15}+8.11
& \cellcolor{gray!15}+18.87
& \cellcolor{gray!15}+14.40
& \cellcolor{gray!15}-9.73
& \cellcolor{gray!15}+23.58
& \cellcolor{gray!15}-5.33 \\

\midrule

\multirow{3}{*}{TUM-VI [720]}
& Baseline ATE
& \underline{0.354} & 0.386 & 0.365 & 0.358 & \underline{0.344} & 0.377 \\

& Coupled ATE
& 0.369 & \underline{0.364} & \underline{0.340}
& \underline{0.356} & 0.348 & \underline{0.341} \\

& \cellcolor{gray!15}$\Delta_{\mathrm{med}}$ (\%)
& \cellcolor{gray!15}-4.24
& \cellcolor{gray!15}+5.58
& \cellcolor{gray!15}+6.85
& \cellcolor{gray!15}+0.56
& \cellcolor{gray!15}-1.31
& \cellcolor{gray!15}+9.55 \\

\midrule
\multicolumn{8}{c}{\textit{Mid-flight perturbation at 10 s}} \\
\midrule

\multirow{3}{*}{EuRoC [210]}
& Baseline ATE
& -- & 0.155 & \underline{0.278} & 0.468 & 0.524 & 0.655 \\

& Coupled ATE
& -- & \underline{0.153} & 0.378
& \underline{0.350} & \underline{0.317} & \underline{0.346} \\

& \cellcolor{gray!15}$\Delta_{\mathrm{med}}$ (\%)
& \cellcolor{gray!15}--
& \cellcolor{gray!15}+1.29
& \cellcolor{gray!15}-35.97
& \cellcolor{gray!15}+25.21
& \cellcolor{gray!15}+39.50
& \cellcolor{gray!15}+47.18 \\

\midrule

\multirow{3}{*}{TUM-VI [600]}
& Baseline ATE
& -- & 0.370 & \underline{0.364} & 0.377 & \underline{0.345} & \underline{0.355} \\

& Coupled ATE
& -- & \underline{0.369} & 0.375
& \underline{0.357} & 0.356 & 0.373 \\

& \cellcolor{gray!15}$\Delta_{\mathrm{med}}$ (\%)
& \cellcolor{gray!15}--
& \cellcolor{gray!15}+0.27
& \cellcolor{gray!15}-3.02
& \cellcolor{gray!15}+5.31
& \cellcolor{gray!15}-3.19
& \cellcolor{gray!15}-5.07 \\

\bottomrule
\end{tabular}
\end{table}

We next evaluate the proposed online calibration framework, RACE, when coupled with a downstream Visual-SLAM (VSLAM) system. Unlike the standalone experiments, where the 2D-3D correspondences and camera pose are assumed to be known, here both are obtained directly from the VSLAM estimates. This setting therefore evaluates the complete closed-loop interaction between online calibration and state estimation analyzed in Sec.~\ref{sec:slam}. We compare two configurations: the nominal VSLAM pipeline, denoted \emph{\textbf{Baseline}}, against the same pipeline coupled with the RACE, denoted \emph{\textbf{Coupled}} system. Performance is measured using absolute trajectory error (ATE), where lower values indicate more accurate trajectory estimation.

We consider two intrinsic-perturbation settings. (i) \textit{\textbf{Initial perturbation}}: the sequence starts with offset intrinsics, representing operation when accurate intrinsic parameters are unavailable at initialization. (ii) \textit{\textbf{Mid-flight perturbation}}: the system is initialized with the ground-truth intrinsics, and an intrinsic offset is introduced at \(t=10\)s, representing a mid-flight change in camera intrinsics. We evaluate perturbation magnitudes ranging from \{5\% to 25\%\} relative to the nominal intrinsics, with \{0\%\} included as the reference condition. Under each perturbation, the Baseline operates with the perturbed intrinsics throughout, whereas coupled system (RACE+VSLAM) updates the camera intrinsics online and feeds the refined parameters back to the VSLAM pipeline.

\textbf{{Datasets}}: We evaluate on two real-world datasets, EuRoC and TUM-VI, using seven and 20 sequences, respectively. Because VSLAM (ORB-SLAM3\cite{campos2021orb}) can be nondeterministic, each sequence is run three times per condition, and the median ATE over the three runs is reported. This results in 252 and 720 evaluation runs for the EuRoC and TUM-VI initial-perturbation experiments, respectively, and 210 and 600 runs for the corresponding mid-flight experiments Table \ref{tab:vslam_summary_transposed}.

\textbf{Metric:}
For each perturbation level $p$, we first collect the ATE obtained on every sequence for the Baseline and coupled system (RACE+VSLAM). We then summarize each method using the median ATE across sequences, referred to as the dataset-level median ATE.

For sequence $i$, let $B_{i,p}$ and $R_{i,p}$ denote the Baseline and RACE+VSLAM ATE, respectively. The dataset-level medians are $\widetilde{B}_{p}
= \operatorname{median}_{i \in \mathcal{S}_{p}}
\left(B_{i,p}\right),
\widetilde{R}_{p}
= \operatorname{median}_{i \in \mathcal{S}_{p}}
\left(R_{i,p}\right)$, where $\mathcal{S}_{p}$ denotes the set of sequences at perturbation level $p$. We then report the relative change in median ATE as:
\begin{equation}
\Delta_{\mathrm{med}}(p)
=
100
\frac{\widetilde{B}_{p}-\widetilde{R}_{p}}
{\widetilde{B}_{p}},
\label{eq:vslam_median_improvement}
\end{equation}
where $\Delta_{\mathrm{med}}>0$ indicates that coupled system achieves a lower dataset-level median ATE than the Baseline, while $\Delta_{\mathrm{med}}<0$ indicates a higher median ATE.

\textbf{Results:} Table~\ref{tab:vslam_summary_transposed} summarizes the median trajectory error across EuRoC and TUM-VI. At nominal calibration ($0\%$), the two pipelines remain comparable. On EuRoC, the median ATE changes from $0.037$~m for the Baseline to $0.034$~m with Coupled system (RACE+VSLAM), while on TUM-VI the corresponding values are $0.354$~m and $0.369$~m. Thus, introducing online adaptation does not substantially alter VSLAM performance when intrinsics parameters are already correctly initialized.

\begin{figure}[t]
\centering
\figC{\includegraphics[width=0.85\linewidth]{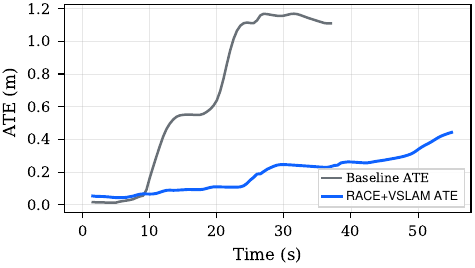}}
\caption{Illustrative EuRoC V1\_02 case at a 10\% initial offset: RACE+VSLAM has lower prefix ATE than Baseline ($\Delta$ATE $+58.2\%$).}
\label{fig:core_self_consistency}
\end{figure}

\begin{figure}[t]
    \centering
    \figC{\includegraphics[width=0.9\columnwidth]{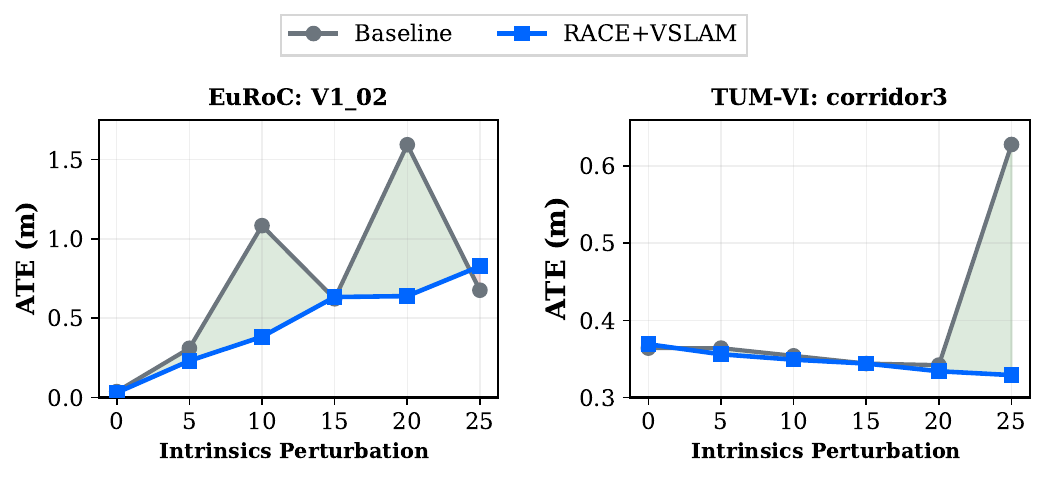}}
    \caption{Representative trajectory ATE under increasing intrinsic perturbation for EuRoC V1\_02 and TUM-VI corridor3.}
    \label{fig:representative_vslam_sequences}
\end{figure}

(i) \textbf{Initial Perturbations}: We observe that the effect of online calibration is more pronounced on EuRoC, see Table \ref{tab:oeuroc_init_10s} and \ref{tab:vslam_summary_transposed}. Coupled system (RACE+VSLAM) reduces the median ATE by
$18.87\%$, $14.40\%$, and $23.58\%$ for the $5\%$, $10\%$, and $20\%$
perturbations, respectively. The $15\%$ and $25\%$ cases remain
sequence-dependent, with median changes of $-9.73\%$ and $-5.33\%$. The effect of increasing intrinsic perturbation is illustrated in Fig.~\ref{fig:representative_vslam_sequences} for sequence V1\_02, while Fig.~\ref{fig:core_self_consistency} highlights the corresponding trajectory behavior at a \(10\%\) perturbation, where RACE+VSLAM reduces the ATE from \(1.083\)~m to \(0.383\)~m. The complete sequence-level results in Table~\ref{tab:oeuroc_init_10s} show that the benefit varies across trajectories, but can be substantial when the VSLAM estimate is sensitive to intrinsic calibration error. {This sensitivity is the VSLAM gain $\gamma_s$ in~\eqref{eq:slam_io}. On most EuRoC sequences, the Baseline ATE grows roughly in proportion to the intrinsic offset (Table~\ref{tab:oeuroc_init_10s}), while on TUM-VI it stays nearly flat. The rate of growth of the Baseline ATE does not predict how much the coupled system changes it.}

As summarized in Table~\ref{tab:vslam_summary_transposed}, TUM-VI exhibits only modest variation in the dataset-level median ATE as the initial intrinsic perturbation increases from \(5\%\) to \(25\%\). The corresponding sequence-level relative ATE changes in Fig.~\ref{fig:tumvi_violin} are likewise concentrated around zero for most perturbation levels. This behavior is highlighted in Fig.~\ref{fig:representative_vslam_sequences} for TUM-VI corridor3, where the Baseline and coupled system trajectory errors remain close across most perturbation levels, with a larger separation appearing only at the highest perturbation. Consequently, the difference between the Baseline and coupled system is less pronounced on TUM-VI, with median ATE changes of \(+5.58\%\), \(+6.85\%\), \(+0.56\%\), \(-1.31\%\), and \(+9.55\%\) from \(5\%\) to \(25\%\), respectively.

\begin{figure}[t]
\centering
\figC{\includegraphics[width=0.85\linewidth, trim=0 0 0 0, clip]{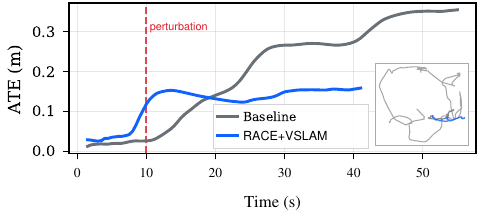}}
\caption{Illustrative EuRoC V1\_02 case with a 20\% intrinsic perturbation at 10\,s. The top panel shows prefix ATE.}
\label{fig:core_midflight_rescue}
\end{figure}

(ii) \textbf{Mid-flight Perturbation}: The  experiment is particularly relevant to long-duration robotic operation, since the calibration change occurs after VSLAM has already been
initialized. On EuRoC, Coupled system (RACE+VSLAM) remains close to the Baseline at the
$5\%$ perturbation and provides substantial median ATE reductions for larger
changes: $25.21\%$, $39.50\%$, and $47.18\%$ at $15\%$, $20\%$, and
$25\%$, respectively, see Table \ref{tab:vslam_summary_transposed}. This behavior is illustrated in Fig. \ref{fig:core_midflight_rescue} for sequence V1\_02 under a \(20\%\) mid-flight intrinsic perturbation, where coupled system achieves a lower trajectory ATE than Baseline after the perturbation is introduced. The $10\%$ condition is an exception, for which the median ATE increases from $0.278$~m to $0.378$~m. This variation highlights that trajectory accuracy depends not only on intrinsic accuracy but also on the sequence-specific interaction between feature, geometry and motion.

On TUM-VI, the corresponding mid-flight differences remain comparatively small. As shown in Table \ref{tab:vslam_summary_transposed}, the median relative changes range from $-5.07\%$ to $+5.31\%$ across the tested perturbations. In this regime, the coupled estimator therefore largely preserves the trajectory accuracy of the original VSLAM system while continuously adapting the intrinsic parameters.

\begin{figure}[t]
\centering
{\includegraphics[width=\columnwidth]{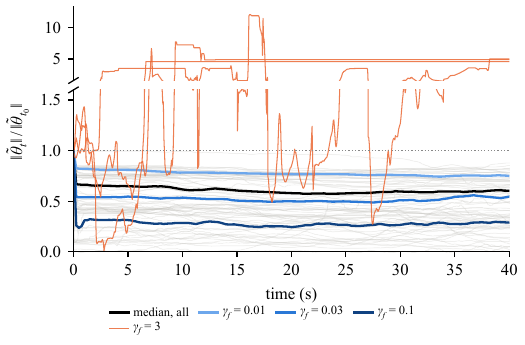}}
\caption{{Normalized focal-length error following a 20\% mid-flight perturbation across seven EuRoC sequences. 
Gray lines represent individual runs, while black and 
blue lines denote the overall and gain-wise medians, 
respectively. Orange lines show error amplification 
at a larger gain ($\gamma_f=3$). {Here $\gamma_f$ is the adaptation gain on $f_x$ and $f_y$ in~\eqref{eq:update_law}.}}}
\label{fig:coupled_theory}
\end{figure}

{\textbf{\textbf{Validation of Theorem~\ref{thm:coupled}:}}  \label{sec:coupled_validation}
As established in Section~\ref{sec:slam:stability}, local 
input-output stability of coupled system (RACE+VSLAM) is guaranteed under the small-gain condition $K_r\gamma_s < 1$, where $K_r$ depends on the adaptation gain $\Gamma$ through both the contraction factor $\rho_r$ and disturbance sensitivity  $\gamma_r$. To investigate this relationship experimentally, we evaluate the normalized intrinsic estimation error, following a 20\% mid-flight focal-length perturbation across seven EuRoC sequences for various adaptation gains, while keeping the principal point fixed at the image center. {The adaptation gain is then $\Gamma = \mathrm{diag}(\gamma_f, \gamma_f)$, Fig.~\ref{fig:coupled_theory} varies the focal-length gain $\gamma_f = \gamma_{f_x} = \gamma_{f_y}$, which enters the condition through $K_r$.} With $\|\Gamma\| = \gamma_f$, the gain in~\eqref{eq:race_gains} is $\gamma_r = \zeta\,\gamma_f\,\bar{\Phi}\,L_J$, and the small-gain condition~\eqref{eq:smallgain_condition} reads,
\begin{equation}
  {\gamma_f\,\gamma_s < \frac{1-\rho_r}{\zeta\,\bar{\Phi}\,L_J},}
  \label{eq:gain_product}
\end{equation}
{where $\rho_r$ also depends on $\gamma_f$.} For better readability, Fig. \ref{fig:coupled_theory} 
shows the results for selected adaptation gains. For $\gamma_f \in \{0.01, 0.03, 0.1\}$, the estimation error remains bounded over the evaluation period, whereas larger gains ($\gamma_f \geq 3$) lead to substantial error amplification. These observations are consistent with the small-gain analysis and highlight the importance of gain selection in maintaining the stability of the coupled system.
Under the evaluated conditions, adaptation gains in the 
range $0.03$-$0.1$ offer a favorable trade-off between 
convergence speed and closed-loop stability. For long-term 
operation, gain selection should account for the sensitivity  of the VSLAM subsystem.}

Overall, these experiments show that RACE can be coupled directly to a downstream VSLAM estimator and operate online without requiring the SLAM pipeline to be restarted. When trajectory estimation is sensitive to intrinsic error, online adaptation can substantially reduce ATE, particularly following larger mid-flight perturbations. When VSLAM is comparatively insensitive to the perturbation, as observed for many TUM-VI sequences, the coupled system largely preserves the nominal trajectory accuracy.

\input{results/manuscript/vslam/include_main_vslam_bundle.tex}

%% file: results/manuscript/vslam/include_main_vslam_bundle.tex
\input{results/manuscript/vslam/main/tex/vslam_tables_and_perturb_lines}
\input{results/manuscript/vslam/main/tex/vslam_core_figures}

%% file: results/manuscript/vslam/main/tex/vslam_tables_and_perturb_lines.tex
\input{results/manuscript/tables/vslam/main/table_D1_main_vslam_summary.tex}
\input{results/manuscript/tables/vslam/main/table_D2_euroc_overall.tex}
\input{results/manuscript/tables/vslam/main/table_D3_tumvi_overall.tex}

%% file: manuscript/sections/08_conclusion.tex
\section{Conclusion}
\label{sec:conclusion}


We presented RACE, an online adaptive camera calibration 
algorithm that operates in real time without pre-collected 
calibration data, batch optimization, or GPU resources. 
The method employs a lightweight control-theoretic update 
law that continuously adapts intrinsic parameters without 
interrupting system operation. Our theoretical analysis 
establishes global stability and exponential parameter 
convergence under noise-free and persistently exciting 
conditions, as well as global uniform ultimate boundedness 
under bounded measurement noise and intrinsic drift. Applied to streaming observations with known geometry, the update law provably recovers the true intrinsics from arbitrary initialization. When embedded within a visual SLAM pipeline (RACE+VSLAM), it forms a feedback loop whose local input-output stability is established under explicit small-gain and VSLAM-regularity assumptions. The coupled experiments demonstrate that online intrinsic adaptation can reduce trajectory error in VSLAM under calibration perturbations. On EuRoC, the coupled system reduces the dataset-level median ATE by up to $23.58\%$ under initial perturbations and $47.18\%$ under mid-flight perturbations. On TUM-VI, the ATE changes only modestly across the tested perturbations, with the coupled system achieving performance comparable to the baseline. These results demonstrate the feasibility of continuous intrinsic adaptation within an operating VSLAM pipeline without explicit recalibration.

\section*{AI Use Disclosure}
We used OpenAI Codex to proofread, fix spelling and grammar in the text of all sections, and to write code for figures. The authors checked every result against the experiment data and take full responsibility for the content.

%% file: manuscript/sections/09_acknowledgments_and_references.tex
\bibliographystyle{IEEEtran}
\bibliography{TRO2026}



%% file: results/manuscript/vslam/supplement/tex/vslam_requested_tables.tex
\clearpage

\input{results/manuscript/tables/vslam/supplement/table_SD2_euroc_compact_base_race.tex}
\input{results/manuscript/tables/vslam/supplement/table_SD3_tumvi_compact_base_race.tex}
\input{results/manuscript/tables/vslam/supplement/table_SD4_tartanair_compact_base_race.tex}